\documentclass{article}

\usepackage{microtype}
\usepackage{graphicx}
\usepackage{booktabs}
\usepackage[hyperfootnotes=false]{hyperref}
\usepackage[preprint]{icml2027}
\hypersetup{pdfsubject={Preprint}}
\usepackage{amsmath}
\usepackage{amssymb}
\usepackage{algorithm}
\usepackage{algorithmic}

\AddToHook{env/table/begin}{\hypersetup{allcolors=black}}
\AddToHook{env/table*/begin}{\hypersetup{allcolors=black}}
\AddToHook{env/figure/begin}{\hypersetup{allcolors=black}}
\AddToHook{env/figure*/begin}{\hypersetup{allcolors=black}}
\newcommand{\tableref}[2]{#2~\citep{#1}}
\icmltitlerunning{SciHelix: Role-Aware Evidence Routing}

\begin{document}

\setlength{\textfloatsep}{14pt minus 2pt}
\setlength{\floatsep}{10pt minus 2pt}
\setlength{\intextsep}{10pt minus 2pt}

\twocolumn[
  \icmltitle{SciHelix: Role-Aware Evidence Routing\texorpdfstring{\\}{\space}%
    for Heterogeneous Knowledge Composition in Scientific Agents}
  \icmlsetsymbol{sep}{\kern-0.15em,}
  \begin{icmlauthorlist}
    \icmlauthor{Chang Zong}{zust,sep,lab}\quad
    \icmlauthor{Yizhuang Dai}{pryos}\quad
    \icmlauthor{Lei Zhang}{zust}\quad
    \icmlauthor{Jian Wan}{lab}
  \end{icmlauthorlist}
  \icmlaffiliation{zust}{\,Zhejiang University of Science and Technology, Hangzhou,~China.\newline}
  \icmlaffiliation{lab}{\,Zhejiang Key Laboratory of Biomedical Intelligent\newline
    \hspace*{4.33pt}Computing Technology, Hangzhou,~China.\newline}
  \icmlaffiliation{pryos}{\,Pryos Intelligent Technology Co.,~Ltd., Hangzhou,~China}
  \icmlcorrespondingauthor{Chang Zong}{\href{mailto:zongchang@zust.edu.cn}{zongchang@zust.edu.cn}}
  \icmlkeywords{Scientific Agents, Heterogeneous Knowledge Composition, Role-Aware Evidence Routing, Representation Learning}
  \vskip 0.3in
]
\printAffiliationsAndNotice{\raggedright\hspace*{-11.55pt}\fontsize{8}{9.5}\selectfont\hyphenpenalty=10000\relax}

\begin{abstract}
A scientific agent may retrieve the right formula yet overlook a tool
that supplies a missing input, especially when the tool comes from
another field and uses different terminology.
We introduce SciHelix, a plug-in that learns when an agent needs
more evidence and which resource complements its existing plan.
Its role-aware routing matches one resource's outputs to another's
inputs across sources, domains, and knowledge types. From paired
solver trials, SciHelix learns how to combine these matches with
semantic relevance.
Across five benchmarks and 21,840 paired runs, applying SciHelix to a
Qwen3.5-9B agent improves accuracy by 0.88 to 3.63 percentage points.
Heterogeneous evidence appears in 391 of 511 corrections, and the agent
retains at least 96.3\% of initially correct answers on each benchmark.
While total token use rises by 46.4\%, 59.3\% of runs require no
additional tokens. The gains vary across benchmarks, but the results
show that agents can improve accuracy by supplementing an existing
selector's evidence with heterogeneous resources as needed.
Code is available at \href{https://github.com/ZUST-BIT/SciHelix}{\small github.com/ZUST-BIT/SciHelix}.
\end{abstract}

\section{Introduction}
\label{sec:intro}
\begin{figure}[t]
    \centering
    \includegraphics[width=\columnwidth]{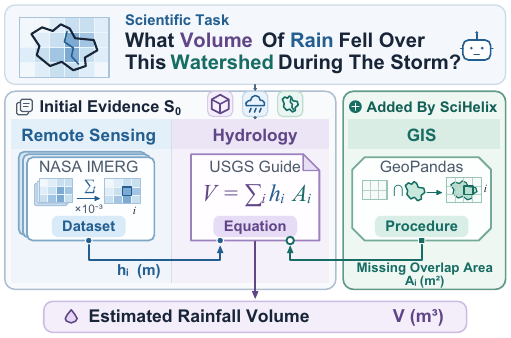}
  \caption{To calculate rainfall volume, SciHelix extends a plan that
    already contains rainfall depths and a volume equation. A GIS
    procedure supplies the missing overlap areas.}
    \label{fig:motivation}
\end{figure}

Scientific agents often combine external resources to interpret data
and perform calculations~\cite{bragg2026astabench,pmlr-v306-shen26aa,liu2026reftool}.
Even when an agent retrieves the right formula and dataset, it may
lack an input that a tool from another field can supply. In the
example in Figure~\ref{fig:motivation}, converting rainfall depths
to a volume requires the area each measurement represents. A
mapping tool can supply this missing input by calculating how much
of each measurement region lies within the watershed.

Whether the tool is useful depends on the evidence already available.
If the dataset lists the areas, the agent can apply the formula
directly. If they are missing, however, ranking resources by similarity
to the question may favor another explanation of the formula over
the tool~\cite{lee-etal-2025-shifting,liu-etal-2026-graph-skills}.
Retrieving more material indiscriminately can also distract the
solver~\cite{shim2026beyond}. The agent therefore needs to recognize
when its evidence is sufficient and, when a gap remains, identify a
resource that can fill it.

Existing methods can select resources jointly or follow dependencies
between them~\cite{lee-etal-2025-shifting,pmlr-v267-gutierrez25a,liu-etal-2026-graph-skills}.
We ask how an agent can improve an evidence plan \emph{after} a
selector has assembled it. To identify gaps in the plan, we draw on
structure-mapping theory, which emphasizes how relations align across
domains~\cite{GENTNER1983155}. Alongside each resource's description,
we represent the roles of its inputs and outputs. These roles reveal
how another resource could supply a missing input or use an output
the plan already provides.

We call a combination \emph{heterogeneous} when its resources differ
in source, scientific domain, or knowledge type. We hypothesize that
such combinations can repair errors even on benchmarks that do not
explicitly require them. The frequency of these repairs should vary
across benchmarks because tasks differ in what the initial plan lacks
and what the knowledge pool can supply. Since several resources may
appear to fill the same gap, we further hypothesize that solver
outcomes can teach an agent when to try an addition and which
resource to choose.

To test these hypotheses, we introduce \textbf{SciHelix}, a plug-in
that uses the input and output roles of resources to decide when to
extend an agent's evidence plan and which resource to add.
SciHelix learns this \emph{role-aware evidence routing} by comparing
the same solver's answers when it tries an addition, retries the
original plan, or uses alternative evidence. A successful retry, for
instance, suggests that the solver could correct its answer without
new evidence. At inference, the agent retains the original plan and
can return its initial answer if the revision fails its checks.

We count an initially wrong answer that becomes correct as a
\emph{repair} and the reverse as a \emph{regression}. Tracking both
outcomes lets us address three questions.
\emph{(RQ1) How does adding SciHelix affect accuracy, answer retention,
and inference cost?} We compare the same workflow with and without
SciHelix across selectors and solver sizes.
\emph{(RQ2) How do learned representations and routing decisions
contribute to these outcomes?} Alongside individual ablations, we
test the decision to try an addition by fixing the candidate, then
compare candidate rankings on the same attempted tasks.
\emph{(RQ3) How often do repairs involve heterogeneous evidence across
benchmarks, and what makes an addition useful?} We examine how the
resources work together and how many distinct tasks benefit.

With a Qwen3.5-9B agent, SciHelix improves accuracy in 43 of 50
selector--benchmark comparisons. When we pool selectors, accuracy rises on all five benchmarks,
and 59.3\% of runs require no extra tokens. When we hold the candidate and
number of attempts fixed, learned screening uses fewer calls than
sentence matching while preserving every grade. Heterogeneous evidence appears
in 391 repairs on 67 of 728 tasks. Depending on the benchmark, these repairs account for
0.87\% to 6.74\% of initial errors. In 207 cases, one resource
supplies an input to another, as in Figure~\ref{fig:motivation}.

Our contributions are summarized as follows.

\noindent\textbf{Heterogeneous knowledge composition.}
We measure how often adding a complementary resource to an existing
plan corrects an error under the same agent and grading rule.

\noindent\textbf{Role-aware evidence routing.}
We pretrain an encoder on resource descriptions and input and
output roles, then use matched solver trials to teach three decision
heads to assess the plan, screen additions, and rank candidates.

\noindent\textbf{Paired evaluation.}
We track accuracy, retention, and cost across five benchmarks and ten
selectors and isolate the effects of screening and partner choice.

\section{Related Work}
\label{sec:work}
\subsection{Scientific Agents and Reference-Guided Tool Use}

Agents use different strategies to gather scientific evidence.
ReAct~\cite{yao2023react} alternates reasoning with actions such as
search, while SciToolAgent~\cite{ding2025scitoolagent} coordinates
tools through a knowledge graph. Published research can also guide
tool use. For instance, RefTool~\cite{liu2026reftool} draws on reference
materials to create and select tools, while related systems turn
research code into callable tools or reuse data from published
studies~\cite{wolflein-etal-2025-llm,miao2026reimagining}.

AstaBench~\cite{bragg2026astabench} evaluates scientific workflows,
while SciAgentBench tests tool use in SciAgentGym~\cite{pmlr-v306-shen26aa}.
To study how agents can build on an initial selection, we adapt ReAct
to search the pool and RefTool to select resources grouped by source
and domain. We then test whether extending either plan helps the same
host agent.

\subsection{Retrieval and Evidence Selection}

HyDE~\cite{gao-etal-2023-precise} guides retrieval with a generated
document, while RankGPT~\cite{sun-etal-2023-chatgpt} uses a language
model to rerank passages. To broaden coverage, SetR~\cite{lee-etal-2025-shifting}
selects passages jointly and graph-based methods follow links between
them~\cite{pmlr-v267-gutierrez25a,guo-etal-2026-beyond-static}.
Other methods prune or compress passages~\cite{xu2024recomp,chirkova2025provence}
to limit distractions~\cite{amiraz-etal-2025-distracting}.

Given existing evidence, C-3PO~\cite{pmlr-v267-chen25an} learns when
to retrieve, how to query, and what to retain, while
U-RAG~\cite{yao2027urag} estimates the gain from another document.
Starting from a plan and an answer, SciHelix learns whether a
heterogeneous resource can supply a missing input and correct an
error that persists under retries or alternative evidence.

\begin{figure*}[t]
    \centering
    \includegraphics[width=\textwidth]{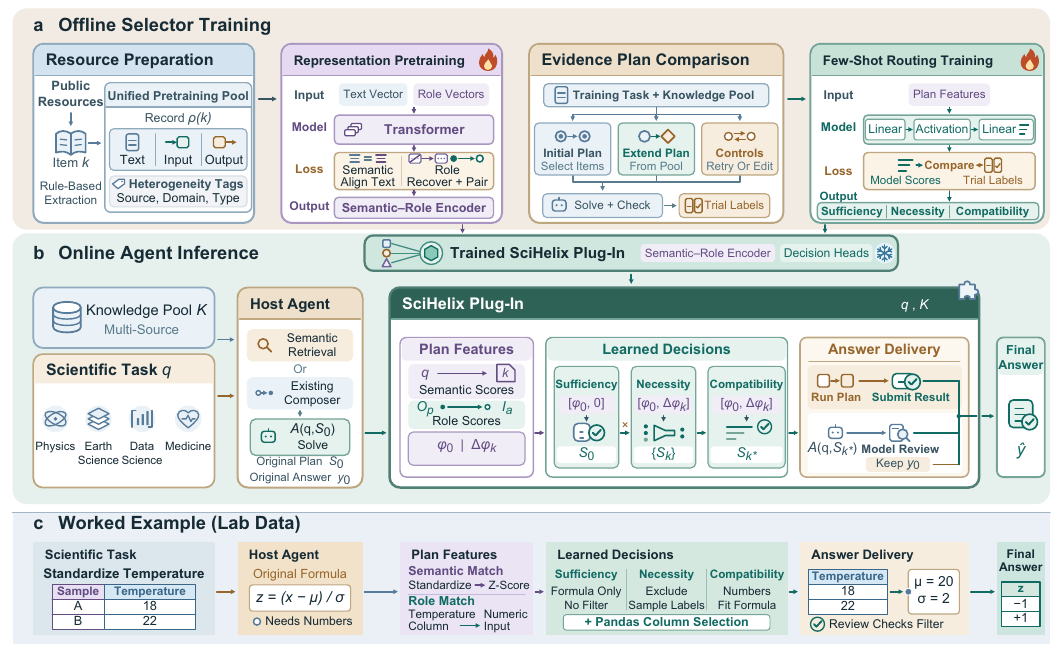}
  \caption{SciHelix learns resource representations and routing decisions offline (a) and uses them to retain or extend the initial
    evidence plan \(S_0\) at inference (b). A unique executable extension can proceed directly to verification. In the worked example (c),
    a Pandas procedure supplies the temperatures required by the original z-score formula.}
    \label{fig:scihelix-method}
\end{figure*}

\subsection{Dependency-Aware Knowledge Composition}

Graph-of-Skills~\cite{liu-etal-2026-graph-skills} retrieves prerequisite
skills through a graph, while Group of Skills~\cite{zeng2026group}
assigns supporting roles relative to a central skill. Similar
dependencies guide tool planning~\cite{10.24963/ijcai.2026/649} and
the construction of training trajectories in SciForge~\cite{pmlr-v306-shen26aa}.

These dependencies alone cannot establish whether another resource
will help on a particular task. Two tasks may require the same
formula, for example, yet only one may supply a necessary measurement. SciHelix therefore uses input and output roles
to identify resources that fill gaps in the current plan and learns
from solver trials when adding one improves the answer.

\section{Problem Formulation}
\label{sec:problem-formulation}

To decide whether to extend a plan, the agent must consider both
the task and the evidence already available. Let \(q\) denote a query
together with any supplied data. Given \(q\), a selector draws from a
knowledge pool \(\mathcal{K}\) to assemble an ordered plan \(S_0\) of
zero or more resources. The host agent \(A\) uses this plan to produce
an initial answer \(y_0=A(q,S_0)\). The plug-in can then retain \(S_0\)
or append evidence \(E\) to form \(S=S_0\mathbin{\|}E\). We call a
combination \emph{heterogeneous} if its resources differ in source,
scientific domain, or knowledge type and \emph{homogeneous} if all
three tags match.

Our goal is to repair errors while preserving correct answers. To
measure both effects, we pair \(y_0\) with the final answer \(\hat{y}\)
for the same task, host, and evaluation protocol. The benchmark grader
\(G\) assigns 1 for a correct answer and 0 otherwise, so the change
in score is
\begin{equation}
    \Delta = G(\hat{y}) - G(y_0).
    \label{eq:incremental-value}
\end{equation}
A repair gives \(\Delta=+1\), a regression gives \(\Delta=-1\), and
an unchanged grade gives \(\Delta=0\). Averaging \(\Delta\) over pairs
yields the accuracy gain. We track cost separately because testing an
addition can consume tokens even when the agent keeps \(y_0\).
Since neither grade is available at inference, SciHelix must judge the
value of an addition from the task, resource descriptions, and input
and output roles.

\section{SciHelix}
\subsection{Framework Overview}
\label{sec:scihelix-overview}

Figure~\ref{fig:scihelix-method}(a) shows how SciHelix learns to
estimate the value of extending \(S_0\). We pretrain a semantic--role
encoder to represent what each resource does, requires, and provides.
We then vary the evidence available to the same solver and train three
decision heads using the resulting grades and input--output checks.
Together, the frozen encoder and heads form the plug-in that follows
the initial selector in Figure~\ref{fig:scihelix-method}(b).
At inference, \emph{Sufficiency} helps decide whether to keep \(S_0\).
If more evidence could help, the agent can verify a unique executable
extension directly. When choosing among alternatives, \emph{Necessity}
screens heterogeneous additions and \emph{Compatibility} ranks the
remaining plans. The agent then checks whether to replace \(y_0\).

\subsection{Preparing Heterogeneous Resources}
\label{sec:scihelix-representation}

Guided by structure-mapping theory~\cite{GENTNER1983155}, we record
what each resource requires and provides. We apply the extraction rules
in Appendix~\ref{app:training} to public resources to build the shared
pool, representing each \(k\in\mathcal{K}\) as
\[
    \rho(k) = (x_k, I_k, O_k, h_k),
\]
where \(x_k\) is the title and text, \(I_k\) and \(O_k\) are the documented
input and output roles, and \(h_k\) contains the source, domain, and knowledge
type tags.

A resource's text helps identify a relevant operation, while its roles
indicate how to supply the inputs. In Figure~\ref{fig:scihelix-method}(c),
the request to standardize temperatures leads the agent to a z-score
formula. The formula needs a numeric temperature column, which a Pandas
filter can supply. Thus, even though the agent retrieves the formula
first, information flows from the filter to the formula. The role type
describes the value passed between them, whereas the knowledge type
identifies each resource as a procedure or formula.

We use role types to construct two pretraining tasks. Let
\(r_k=(x_k,\tilde I_k,\tilde O_k)\) contain the text and the role types
derived from \(I_k\) and \(O_k\). For role recovery, we mask inputs and
outputs independently and predict the observed types \(r_{k,s}\) on
each masked side \(s\). For pair prediction, we sample ordered pairs
across sources, allowing knowledge types to agree or differ. A pair
is positive when the first resource's output types overlap the
second's input types.
\[
\begin{aligned}
    \text{Role recovery}\quad &
    \operatorname{mask}_s(r_k) \mapsto r_{k,s},\\
    \text{Pair prediction}\quad &
    (r_i,r_j) \mapsto \mathbf{1}[\tilde O_i \cap \tilde I_j \ne \varnothing].
\end{aligned}
\]
Type overlap gives only weak supervision because two resources can
agree on an array type yet require different units or layouts. We
therefore use solver trials to learn when a potential match helps
the agent solve a particular task.

\subsection{Training the Encoder and Decision Heads}
\label{sec:scihelix-training}

The semantic--role encoder projects a frozen BGE text embedding and two
multi-hot role vectors to three tokens. The two role vectors share a
projection, so we add distinct learned identifiers to distinguish inputs
from outputs. A four-layer Transformer then processes the tokens, and
separate projections yield normalized semantic, input, and output
vectors. The pretraining objective in Figure~\ref{fig:scihelix-method}(a)
sums a semantic loss for cosine alignment and a role loss for masked
recovery and directed pair prediction.
\[
    \mathcal{L}_{\mathrm{semantic}}=\alpha\mathcal{L}_{\mathrm{align}},
    \qquad
    \mathcal{L}_{\mathrm{role}}=\mathcal{L}_{\mathrm{recover}}
                             +\beta\mathcal{L}_{\mathrm{pair}}.
\]
The weights \(\alpha\) and \(\beta\) scale alignment and pair
prediction, respectively. To complement semantic relevance, we score
a potential link by taking the dot product of one resource's output
vector and the other's input vector. We select a checkpoint on held-out
source modules and freeze the encoder before training the heads.

Even resources with identical role types can perform different
operations, such as computing the mean or maximum of a series.
To learn which operation helps, we run matched trials using each
benchmark's pool. Starting from \(S_0\) or a preset resource, the same
solver tries an addition, retries the plan, or uses alternative
evidence. With the seed and limits fixed, we derive labels from final
grades and checks of the proposed links.

To predict these outcomes, we combine two kinds of scores with task and
plan statistics in \(\phi(q,S)\). Semantic Scores measure how well
resources match the task, while Role Scores measure how well outputs
match required inputs. For an extension \(S_k=S_0\mathbin{\|}(k)\), let
\(\phi_0=\phi(q,S_0)\) and \(\Delta\phi_k=\phi(q,S_k)-\phi_0\). The
three heads in Figure~\ref{fig:scihelix-method}(a) share a hidden
layer and predict probabilities from these features.
\[
\begin{aligned}
\text{Sufficiency}\quad &[\phi(q,S),\mathbf{0}] \mapsto p_{\mathrm{suf}}(S),\\
\text{Necessity}\quad &[\phi_0,\Delta\phi_k] \mapsto p_{\mathrm{nec}}(S_k),\\
\text{Compatibility}\quad &[\phi_0,\Delta\phi_k] \mapsto p_{\mathrm{comp}}(S_k).
\end{aligned}
\]
Sufficiency predicts whether a plan yields a correct answer, while
Necessity estimates whether a heterogeneous addition repairs an error
that the control trials fail to fix. Compatibility estimates whether one
resource supplies an input the other requires. We train each head
on its observed labels, as summarized in Table~\ref{tab:training-supervision}
in Appendix~\ref{app:training}, and freeze all three for inference.

\begin{table*}[t]
  \centering
  \small
  \caption{We compare the accuracy of a Qwen3.5-9B agent before and after applying SciHelix to each selector's plan.
Boldface marks the highest final accuracy, underlining marks the highest repair rate (share of initial errors corrected), and shading
marks the largest displayed gain. We compute gains in percentage points (pp) from unrounded counts.}
  \label{tab:scihelix-main-results}
    \newcommand{\tablelabelsize}{\fontsize{8}{10}\selectfont}
  \newcommand{\benchmarklabel}[2]{%
    \makebox[61.2pt][c]{\shortstack[c]{{\small\textbf{#2}\vphantom{\textbf{Ag}}}\\[1pt]{\tablelabelsize\citep{#1}}}}}
  \newcommand{\accpair}[2]{#1\kern.65pt\(\scriptstyle\to\)\kern.65pt#2}
  \newcommand{\resultcell}[2]{\makebox[42pt][r]{#1}\kern1.2pt\makebox[18pt][r]{#2}}
  \newcommand{\metricheads}{\resultcell{\makebox[42pt][c]{\footnotesize Accuracy}}{\shortstack[r]{\scriptsize Repair\\\scriptsize Rate}}}
  \definecolor{gainwash}{RGB}{229,239,244}
  \newcommand{\gainpair}[2]{\begingroup\setlength{\fboxsep}{0pt}%
    \colorbox{gainwash}{\makebox[42pt][r]{\strut\accpair{#1}{#2}}}\endgroup}
  \setlength{\tabcolsep}{0pt}
  \renewcommand{\arraystretch}{1.08}
  \fontsize{8}{10}\selectfont
  \begin{tabular*}{\textwidth}{@{}l@{\extracolsep{\fill}\hspace{3.8pt}}*{4}{c@{\hspace{3.0pt}}}c@{}}
    \toprule
    Knowledge Selector
      & \benchmarklabel{pmlr-v235-wang24z}{SciBench}
      & \benchmarklabel{pmlr-v202-lai23b}{DS-1000}
      & \benchmarklabel{khandekar2024medcalcbench}{MedCalc}
      & \benchmarklabel{xiao2026geommbench}{GeoMMBench}
      & \benchmarklabel{pmlr-v306-shen26aa}{SciAgentGym} \\
    \cmidrule(lr){2-2}\cmidrule(lr){3-3}\cmidrule(lr){4-4}\cmidrule(lr){5-5}\cmidrule(l){6-6}
    {\footnotesize Original \(\to\) \textbf{+SciHelix}}
      & \metricheads & \metricheads & \metricheads & \metricheads & \metricheads \\
    \midrule
    {\tablelabelsize\tableref{robertson2009bm25}{BM25}}
      & \resultcell{\accpair{53.27}{53.27}}{0.00}
      & \resultcell{\accpair{32.87}{33.80}}{3.79}
      & \resultcell{\accpair{36.33}{39.51}}{5.00}
      & \resultcell{\accpair{58.46}{58.08}}{0.93}
      & \resultcell{\accpair{66.67}{\textbf{72.73}}}{\underline{18.18}} \\
    {\tablelabelsize\tableref{xiao2024bge}{BGE}}
      & \resultcell{\accpair{53.92}{54.90}}{2.84}
      & \resultcell{\accpair{34.49}{36.11}}{4.24}
      & \resultcell{\accpair{38.58}{41.95}}{5.49}
      & \resultcell{\gainpair{56.15}{58.46}}{6.14}
      & \resultcell{\accpair{65.91}{69.70}}{11.11} \\
    {\tablelabelsize\tableref{abdallah2026llmretrievers}{RRF}}
      & \resultcell{\accpair{56.21}{57.84}}{\underline{3.73}}
      & \resultcell{\accpair{32.64}{33.80}}{4.12}
      & \resultcell{\accpair{37.45}{40.07}}{4.19}
      & \resultcell{\gainpair{56.92}{\textbf{59.23}}}{\underline{6.25}}
      & \resultcell{\accpair{67.42}{68.94}}{4.65} \\
    {\tablelabelsize\tableref{gao-etal-2023-precise}{HyDE}}
      & \resultcell{\gainpair{53.92}{55.56}}{3.55}
      & \resultcell{\accpair{35.19}{\textbf{36.57}}}{3.93}
      & \resultcell{\accpair{38.20}{41.57}}{5.45}
      & \resultcell{\accpair{57.31}{58.08}}{4.50}
      & \resultcell{\accpair{59.85}{62.12}}{5.66} \\
    {\tablelabelsize\tableref{sun-etal-2023-chatgpt}{RankGPT}}
      & \resultcell{\gainpair{52.61}{54.25}}{3.45}
      & \resultcell{\gainpair{30.56}{33.33}}{5.33}
      & \resultcell{\accpair{36.52}{40.07}}{5.60}
      & \resultcell{\accpair{59.62}{58.85}}{2.86}
      & \resultcell{\accpair{68.18}{68.18}}{0.00} \\
    {\tablelabelsize\tableref{lee-etal-2025-shifting}{SetR-Prompt}}
      & \resultcell{\accpair{59.48}{\textbf{59.80}}}{0.81}
      & \resultcell{\accpair{35.42}{\textbf{36.57}}}{3.94}
      & \resultcell{\accpair{35.96}{39.89}}{6.14}
      & \resultcell{\accpair{53.85}{55.00}}{3.33}
      & \resultcell{\accpair{68.94}{71.21}}{7.32} \\
    {\tablelabelsize\tableref{pmlr-v267-gutierrez25a}{HippoRAG~2}}
      & \resultcell{\accpair{55.23}{55.56}}{1.46}
      & \resultcell{\accpair{34.95}{35.65}}{2.14}
      & \resultcell{\accpair{39.14}{\textbf{42.51}}}{5.54}
      & \resultcell{\accpair{57.69}{\textbf{59.23}}}{4.55}
      & \resultcell{\accpair{65.91}{66.67}}{2.22} \\
    {\tablelabelsize\tableref{yao2023react}{ReAct}}
      & \resultcell{\accpair{53.59}{54.58}}{2.11}
      & \resultcell{\accpair{30.79}{32.64}}{4.35}
      & \resultcell{\accpair{37.83}{41.01}}{5.12}
      & \resultcell{\accpair{57.69}{58.85}}{3.64}
      & \resultcell{\accpair{65.91}{65.91}}{0.00} \\
    {\tablelabelsize\tableref{liu2026reftool}{RefTool}}
      & \resultcell{\accpair{55.88}{56.54}}{1.48}
      & \resultcell{\accpair{31.94}{34.03}}{4.76}
      & \resultcell{\accpair{35.96}{39.51}}{5.56}
      & \resultcell{\accpair{55.38}{56.92}}{5.17}
      & \resultcell{\accpair{71.97}{71.97}}{0.00} \\
    {\tablelabelsize\tableref{chirkova2025provence}{Provence-Rerank}}
      & \resultcell{\accpair{57.52}{58.50}}{3.08}
      & \resultcell{\accpair{33.10}{35.65}}{\underline{5.88}}
      & \resultcell{\gainpair{35.58}{41.76}}{\underline{9.59}}
      & \resultcell{\accpair{58.08}{57.31}}{1.83}
      & \resultcell{\gainpair{50.76}{57.58}}{13.85} \\
    \midrule
    Pooled Results & \resultcell{\accpair{55.16}{56.08}}{2.26}
      & \resultcell{\accpair{33.19}{34.81}}{4.26}
      & \resultcell{\accpair{37.15}{40.79}}{5.78}
      & \resultcell{\accpair{57.12}{58.00}}{3.95}
      & \resultcell{\accpair{65.15}{67.50}}{6.74} \\
    Comparisons (Tasks) & 3,060 (102) & 4,320 (144) & 5,340 (178) & 7,800 (260) & 1,320 (44) \\
    Largest Gain (pp) & $+1.63$ & $+2.78$ & $+6.18$ & $+2.31$ & $+6.82$ \\
    Repairs / Regressions & 31 / 3 & 123 / 53 & 194 / 0 & 132 / 63 & 31 / 0 \\
    Answer Retention (\%) & 99.82 & 96.30 & 100.00 & 98.59 & 100.00 \\
    Mean Tokens / Run & \accpair{1,659}{2,666} & \accpair{2,259}{5,010} & \accpair{2,473}{2,562} & \accpair{1,874}{2,535} & \accpair{1,296}{1,296} \\
    \midrule
    SciHelix (Standalone) & 59.15 & 34.49 & 38.95 & 55.00 & 47.73 \\
    \bottomrule
  \end{tabular*}

\end{table*}

\subsection{Evidence Routing and Answer Delivery}
\label{sec:scihelix-inference}

Given the initial plan \(S_0\) and answer \(y_0=A(q,S_0)\), SciHelix
keeps \(y_0\) if the task and \(S_0\) already supply the required
inputs. When coverage is uncertain, Sufficiency can also stop the
search if \(p_{\mathrm{suf}}(S_0)\ge\tau_{\mathrm{suf}}\).
Otherwise, the agent searches for resources relevant to the query
or able to use an output of \(S_0\). If an input is missing, the agent
can include its role in the query to find a resource that provides it.
Each extension preserves the original evidence order and fits the
budget. SciHelix uses the source, domain, and knowledge type tags to
identify heterogeneous combinations.

When the task inputs identify a unique executable extension, SciHelix
can verify it directly. Otherwise, Necessity screens heterogeneous
candidates \(\mathcal C_{\rm het}\) at threshold \(\tau_{\mathrm{nec}}\).
Compatibility then ranks the candidates that pass this check together
with the homogeneous candidates \(\mathcal C_{\rm hom}\), giving
\begingroup
\setlength{\abovedisplayskip}{6pt}
\setlength{\belowdisplayskip}{6pt}
\setlength{\abovedisplayshortskip}{4pt}
\setlength{\belowdisplayshortskip}{6pt}
\[
  \begin{aligned}
    \mathcal V &= \mathcal C_{\rm hom} \cup
      \{k\in\mathcal C_{\rm het}:p_{\mathrm{nec}}(S_k)\ge\tau_{\mathrm{nec}}\},\\
    k^\star &= \arg\max_{k\in\mathcal V}p_{\mathrm{comp}}(S_k).
  \end{aligned}
\]
\endgroup
If no extension qualifies or several tie for the best score, the
agent keeps \(S_0\) and \(y_0\). Algorithm~\ref{alg:evidence-routing}
in Appendix~\ref{app:inference-protocol} summarizes this rule for a
nonempty plan. When \(S_0\) is empty, Sufficiency can instead compare
single resources without calling the host.

For a documented operation, the agent first tries to verify the
result directly. \emph{Run Plan} assigns values to the inputs and
checks the result, which \emph{Submit Result} returns if the check
succeeds. Otherwise, the host solves the task with the extended plan
and \emph{Model Review} compares the answers. SciHelix keeps \(y_0\)
unless the review finds that the revision uses the new evidence to
correct an error or supply a missing step. The benchmark grader
evaluates only the final submission.

As a standalone selector, SciHelix starts from the task and knowledge
pool, scores empty, single-resource, and multi-resource plans within
budget, and passes its selection to the same host. Since there is
no prior selection to extend, Table~\ref{tab:scihelix-main-results}
reports standalone accuracy separately. To measure the gain from
adding SciHelix, we compare the same agent's accuracy with and
without the plug-in, keeping the initial selector fixed.

\section{Experiments and Analysis}
\label{sec:experiments}

\subsection{Experimental Setup}
\label{sec:experimental-setup}

\paragraph{Comparison Modes.}
In the plug-in setting, the agent first uses the evidence selected
by an existing method to produce \(y_0\). We pass both the initial
plan \(S_0\) and \(y_0\) to SciHelix, then grade the initial and final
answers under the same rule. In the standalone comparison, SciHelix builds a plan
for the same agent directly from the pool, as described in
Section~\ref{sec:scihelix-inference}.

\paragraph{Benchmark Tasks.}
We evaluate 728 tasks across five benchmarks.
SciBench~\citep{pmlr-v235-wang24z} and MedCalc-Bench~\citep{khandekar2024medcalcbench},
hereafter MedCalc, cover scientific and clinical calculations,
respectively. DS-1000~\citep{pmlr-v202-lai23b} tests code generation
for data analysis, while GeoMMBench~\citep{xiao2026geommbench} tests
geospatial reasoning from images. For SciAgentGym~\citep{pmlr-v306-shen26aa},
we adapt tool-use tasks from SciAgentBench. Each benchmark grades the
submitted answer, code, or tool result. Table~\ref{tab:registered-run-caps}
in Appendix~\ref{app:data-pool} lists task counts and token limits.

\paragraph{Data Splits.}
We pretrain the semantic--role encoder on a shared pool and use each
benchmark's own pool for routing trials and evaluation. To prevent overlap,
we keep all variants of a question, image, or clinical case in one split.
We fit the heads on training tasks, evaluate them on validation tasks,
and freeze them for testing.

\paragraph{Knowledge Selectors.}
We use BM25~\citep{robertson2009bm25}, BGE~\citep{xiao2024bge},
RRF~\citep{abdallah2026llmretrievers}, and HyDE~\citep{gao-etal-2023-precise}
for retrieval. RankGPT~\citep{sun-etal-2023-chatgpt} and
Provence-Rerank~\citep{chirkova2025provence} rerank retrieved resources.

SetR-Prompt~\citep{lee-etal-2025-shifting} and HippoRAG~2~\citep{pmlr-v267-gutierrez25a}
select evidence using sets and graphs, respectively. As detailed in Appendix~\ref{app:data-pool},
\mbox{ReAct}~\citep{yao2023react} performs one search or lookup and
RefTool~\citep{liu2026reftool} selects resources grouped by source and domain.

\paragraph{Evaluation Protocol.}
We pair runs of the frozen Qwen3.5-9B~\cite{qwen35} solver by task,
selector, and repeat. Ten selectors and three repeats yield 30 pairs
per task, or 21,840 in total. We run standalone selection once per
task per repeat. Alongside the mean of \(\Delta\) in
Equation~\eqref{eq:incremental-value}, we report the fractions of errors
corrected (repair rate) and correct answers preserved (retention).
Following Appendix~\ref{app:inference-protocol}, we count all input
and output tokens, including rejected proposals and reused responses.

\subsection{Workflow Accuracy and Retention (RQ1)}
\label{sec:workflow-results}

Across the 21,840 pairs in Table~\ref{tab:scihelix-main-results},
511 repairs and 119 regressions yield 392 additional correct answers.
Accuracy improves in 43 of 50 selector--benchmark comparisons.
Pooling selectors by benchmark gives gains of 0.88--3.63 percentage
points (pp) and retention of at least 96.30\%. As Table~\ref{tab:selector-flips} in
Appendix~\ref{app:host-selector-results} shows, resampling whole tasks
gives a 95\% bootstrap interval above zero for the accuracy gain
on each benchmark.

\paragraph{Gains Across Selectors.}
Across 2,184 pairs per selector, gains range from 26 additional
correct answers with BM25 to 51 with BGE. To test whether one
benchmark drives these gains, we omit each in turn. All ten
selectors still benefit, with pooled gains of 1.20 to 2.30 pp
across the five exclusions in Table~\ref{tab:task-sensitivity} in
Appendix~\ref{app:host-selector-results}.

\begin{figure}[!t]
  \centering
  \includegraphics[width=\columnwidth]{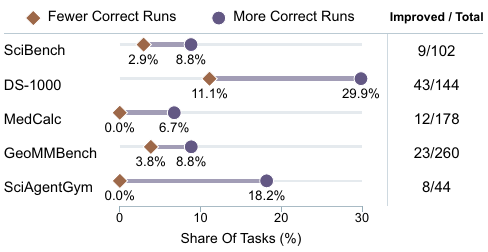}
  \caption{We report the shares of tasks with fewer or more correct answers after applying SciHelix, counting all ten selectors and three repeats per task.}
  \label{fig:family-coverage}
\end{figure}

\paragraph{Variation Across Tasks.}
Since repeated repairs on a few tasks can produce a large gain,
Figure~\ref{fig:family-coverage} compares correct answer counts
over 30 pairs per task. When repairs outnumber regressions,
the task counts as improved just once, even if several selectors benefit.
On MedCalc, accuracy rises by 3.63 pp even
though only 12 of 178 tasks improve, compared with 1.62 pp and
43 of 144 tasks on DS-1000. To test whether the MedCalc gain depends
on extra space for evidence, we restore the original limit of 4,200
characters in place of 8,400, as detailed in Appendix~\ref{app:evidence-allowance}.
SciHelix still repairs 158 errors and preserves all 1,984 correct
answers, raising accuracy by 2.96 pp.

\subsection{Component Contributions (RQ2)}
\label{sec:component-results}

\begin{figure}[!htb]
  \centering
  \includegraphics[width=\columnwidth]{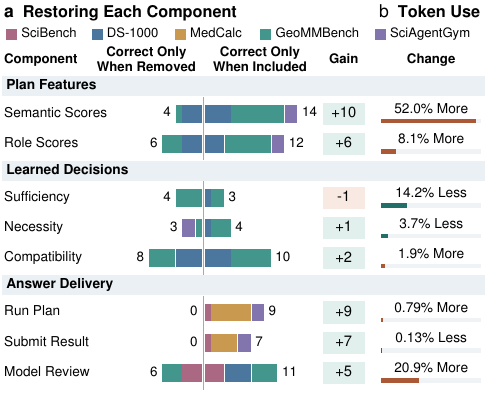}
  \caption{Panel (a) counts tasks solved only without (left) or only with (right) each component. The gain from restoring it equals the right count minus the left. Panel (b) shows the corresponding change in token use.}
  \label{fig:stage-ablation}
\end{figure}

We vary one component at a time on all 728 tasks in the Qwen3.5-9B
agent's first run with BGE. Figure~\ref{fig:stage-ablation} shows how
restoring each component affects correctness and cost, while
Table~\ref{tab:native-routing} in Appendix~\ref{app:decision-ablation}
separates repairs from regressions. To test each feature group, we mask its scores and refit the
heads. Restoring Semantic Scores adds ten correct answers, while
restoring Role Scores raises the count from 359 to 365. Of
the 18 tasks affected by Role Scores, 12 favor the full model,
including 11 repairs, and six favor the ablation.

\paragraph{When to Add Evidence.}
Sufficiency prevents 152 of 481 potential attempts, including 145 that would
leave the grade unchanged. It thus saves 14.2\% of tokens while
retaining 21 of 25 repairs. Necessity saves 3.7\% of tokens and
adds one correct answer. To isolate screening from ranking, we fix
the top BGE candidate in a separate replay. As Table~\ref{tab:fixed-partner}
in Appendix~\ref{app:decision-ablation} shows, screening preserves
all seven repairs achieved by Always Try while saving 144 calls
and 11.0\% of tokens. At 573 attempts per policy, screening uses
31 fewer calls and 3.16\% fewer tokens than sentence matching
without changing any final grade.

\paragraph{Choosing and Using Evidence.}
On the same 329 attempts in the first run, ranking by Compatibility
repairs 21 errors and ranking by BGE repairs 19. Both methods repair
14 of the same errors and each causes four regressions. In the
separate replay, Compatibility repairs two fewer errors but avoids
one regression. The records help explain this small difference.
Of the thirteen errors that at least one candidate corrects, only
seven also have a failing candidate on record. Even with the evidence fixed, the way the agent uses it
matters. In the first run, skipping Run Plan costs nine repairs and
skipping Submit Result costs seven. Model Review protects 11 correct
answers but blocks six repairs.

\subsection{Complementary Evidence in Answer Repairs (RQ3)}
\label{sec:heterogeneity-results}

Given the variation across tasks in Section~\ref{sec:workflow-results},
we ask how often repairs involve heterogeneous evidence.
Table~\ref{tab:heterogeneous-repairs} records 391 such repairs, or
3.42\% of initial errors. They span 67 of 728 tasks, 49 of which
benefit at least twice. After accounting for 80 regressions, these additions
yield 311 of the 392 extra correct answers. MedCalc has more such
repairs than GeoMMBench (189 versus 123), yet they reach fewer
tasks (12 versus 26).

\begin{table}[!htb]
  \centering
  \caption{Across 21,840 pairs for the 9B agent, the repair rate is the share of initial errors corrected with heterogeneous evidence. More Correct gives repairs minus regressions. We count each repaired task once.}

  \label{tab:heterogeneous-repairs}
  \footnotesize
  \setlength{\tabcolsep}{0pt}
  \renewcommand{\arraystretch}{1.09}
  \begin{tabular*}{\columnwidth}{@{}l@{\extracolsep{\fill}}rrrrr@{}}
    \toprule
    Benchmark & Repairs & \shortstack[r]{Repair\\Rate (\%)} &
      Regressions & \shortstack[r]{More\\Correct} & \shortstack[r]{Repaired\\Tasks} \\
    \midrule
    SciBench & 23 & 1.68 & 2 & \textbf{+21} & 6/102 \\
    DS-1000 & 25 & 0.87 & 15 & \textbf{+10} & 15/144 \\
    MedCalc & 189 & 5.63 & 0 & \textbf{+189} & 12/178 \\
    GeoMMBench & 123 & 3.68 & 63 & \textbf{+60} & 26/260 \\
    SciAgentGym & 31 & 6.74 & 0 & \textbf{+31} & 8/44 \\
    \midrule
    \textbf{Pooled} & \textbf{391} & \textbf{3.42} & \textbf{80} &
      \textbf{+311} & \textbf{67/728} \\
    \bottomrule
  \end{tabular*}
\end{table}

\begin{figure}[!t]
  \centering
  \includegraphics[width=\columnwidth,trim=0bp 12bp 0bp 0bp,clip]{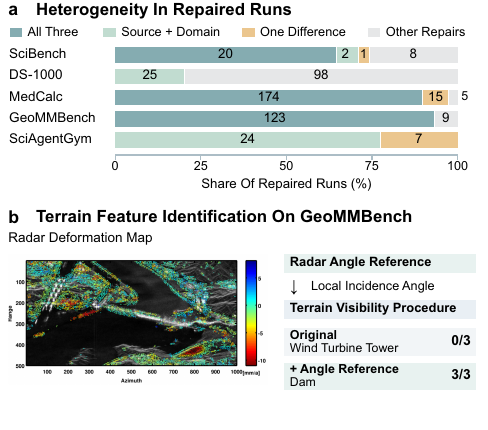}
  \caption{In (a), segment widths show shares of repairs and labels give counts. When just one tag differs, it is type on SciBench, domain on MedCalc, or source on SciAgentGym. Gray indicates no recorded difference. In (b), the agent uses the angle reference to identify the dam in all three runs.}
  \label{fig:repair-evidence}
\end{figure}

\paragraph{How Resources Work Together.}
Figure~\ref{fig:repair-evidence}(a) shows how the resources differ,
while Tables~\ref{tab:adopted-crossings} and~\ref{tab:opportunity-strata}
in Appendix~\ref{app:composition-audit} trace the inputs they supply.
In 207 repairs across 17 tasks, one resource provides an input to
another. For the remaining 184, the records establish only that the
tags differ. Of the 207 linked repairs, 176 span all three dimensions.
Converting height to inches for the Devine formula accounts for
174 of these on seven MedCalc tasks. On five other tasks, a missing
input prevents conversion, leaving all 150 grades unchanged.

\paragraph{Cross-Disciplinary Evidence.}
An input from another discipline can make a procedure usable. In
Figure~\ref{fig:repair-evidence}(b), a radar reference defines the
angle needed to assess terrain visibility. Similarly, in
Figure~\ref{fig:documented-handoffs}(b) in Appendix~\ref{app:case-studies},
a vision algorithm supplies depth to a geodetic formula for elevation.
A substitute with the same tags fails because it requires projection
matrices that the task does not provide.

\subsection{Inference Cost of Selective Routing}
\label{sec:selective-routing-cost}

\begin{figure}[t]
  \centering
  \includegraphics[width=\columnwidth]{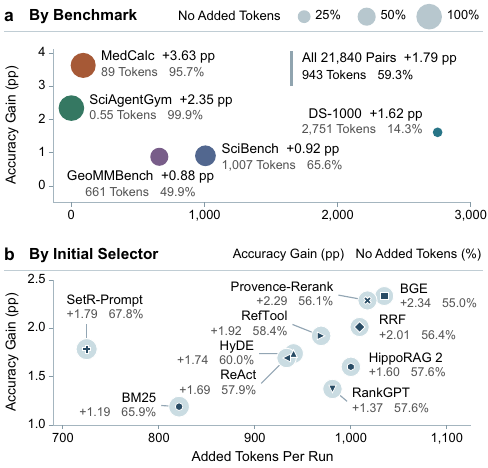}
  \caption{We pool runs of the 9B agent across ten selectors in (a) and five benchmarks in (b). Bubble areas and percentages show the share of runs with no extra tokens.}
  \label{fig:selective-routing-cost}
\end{figure}

Testing additions increases total token use by 46.4\%, or 943 tokens
per run on average. Yet Figure~\ref{fig:selective-routing-cost}(a)
shows that 59.3\% of runs require no extra tokens. The breakdown in
Table~\ref{tab:full-panel-cost} in Appendix~\ref{app:host-selector-results}
helps explain this variation. On MedCalc, the agent gains 3.63 pp for an average of 89 extra
tokens per run. On DS-1000, however, rejected proposals alone
account for 1,674 of the 2,751 extra tokens per run. On
SciAgentGym, tools handle all 31 repairs, and one rejected proposal
accounts for all 725 extra tokens across 1,320 runs.

The cost also depends on the initial selector. In
Figure~\ref{fig:selective-routing-cost}(b), the agent gains the most
with BGE, improving by 2.34 pp at 1,035 extra tokens per run. With
SetR-Prompt, it matches the overall gain of 1.79 pp at 725 extra
tokens per run, partly because 67.8\% of runs use no extra tokens,
compared with 55.0\% for BGE.

\subsection{Gains Across Solver Sizes and Families}
\label{sec:size-robustness}

Table~\ref{tab:size-robustness} shows that SciHelix improves accuracy
in all 15 Qwen3.5 comparisons, with smaller gains at larger scales
on four benchmarks. Stronger solvers leave fewer errors, but the
gain also depends on how often SciHelix can repair them. As
Table~\ref{tab:backbone-scale} in Appendix~\ref{app:backbone-scale}
shows, both the error count and the repair rate fall from 4B to 27B
on SciBench, with the latter dropping from 2.37\% to 0.90\%.
On MedCalc, the repair rate rises from 6.07\% to 7.33\%, offsetting
the decline in errors so that both sizes gain 4.19 pp.

\begin{table}[!ht]
  \centering
  \scriptsize
  \setlength{\tabcolsep}{0pt}
  \renewcommand{\arraystretch}{1.14}
  \caption{We compare accuracy gains (pp) across sizes using ten selectors and three repeats. For model families, we replay one BGE run with the checks in Appendix~\ref{app:solver-family-transfer}.}
  \label{tab:size-robustness}
  \begin{tabular*}{\columnwidth}{@{}l@{\extracolsep{\fill}}rrrr@{\hspace{6pt}}rrr@{}}
\toprule
 & & \multicolumn{3}{c}{Qwen3.5 Sizes} & \multicolumn{3}{c}{Solver Families} \\
\cmidrule(l{2pt}r{2pt}){3-5}\cmidrule(l{2pt}){6-8}
Benchmark & Tasks & 4B & 9B & 27B & Qwen3.5-9B & Gemma & DeepSeek \\
\midrule
SciBench & 102 & +1.11 & +0.92 & +0.23 & +0.98 & +0.98 & +3.92 \\
DS-1000 & 144 & +1.90 & +1.62 & +1.16 & +1.39 & +0.69 & +2.78 \\
MedCalc & 178 & +4.19 & +3.63 & +4.19 & +3.37 & +3.37 & +2.25 \\
GeoMMBench & 260 & +2.04 & +0.88 & +0.73 & +2.31 & +0.38 & +0.77 \\
SciAgentGym & 44 & +3.03 & +2.35 & +2.12 & +4.55 & +4.55 & +2.27 \\
\midrule
\textbf{Pooled} & \textbf{728} & \textbf{+2.47} & \textbf{+1.79} & \textbf{+1.68} & \textbf{+2.34} & \textbf{+1.51} & \textbf{+2.06} \\
\bottomrule
\end{tabular*}

\end{table}

To compare model families, we give all three agents the same BGE
plans and apply the same review rules to their answers. Under these
rules, accuracy rises by 2.34 pp for Qwen3.5-9B, 1.24 pp for Gemma
4 12B, and 2.06 pp for DeepSeek Flash. As Table~\ref{tab:gemma-transfer}
in Appendix~\ref{app:solver-family-transfer} shows, two additional
checks on saved replies affect only Gemma, raising its gain to the
1.51 pp in Table~\ref{tab:size-robustness}. All three agents repair six of the same
errors, including one in a calculation of crystal plane spacing.

\subsection{Repairing the Same Task Across Selectors}
\label{sec:repair-recurrence}

\begin{figure}[!ht]
  \centering
  \includegraphics[width=\columnwidth]{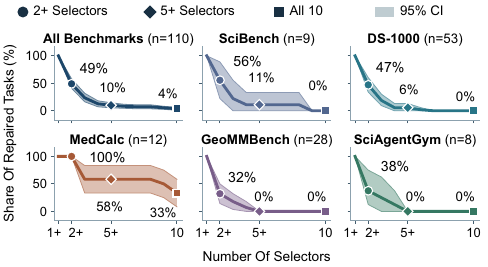}
  \caption{Each panel covers $n$ repaired tasks. The value at 5+ is the share that SciHelix repairs with at least five selectors. Bands show pointwise 95\% bootstrap intervals.}
  \label{fig:repair-recurrence}
\end{figure}

A task can improve in Figure~\ref{fig:family-coverage} even if only
one selector benefits. Figure~\ref{fig:repair-recurrence} therefore
counts each selector once per task if SciHelix repairs an error
in any of three 9B runs. Of 110 repaired tasks, 54 benefit with
at least two selectors (49\%, 95\% CI 41--58\%). Five or more
selectors benefit on 7 of 12 MedCalc tasks (58\%) and 3 of 53
DS-1000 tasks (6\%).

Repairs can recur because different selectors leave the same gap.
On one SciAgentGym task, four selectors chose a formula requiring
liters, but a NIST tool returned cubic meters. In all eight repairs,
SciHelix added an \mbox{OpenStax} formula that accepted the tool
output directly.

\section{Discussion}
\label{sec:discussion}

\noindent\textbf{Interpreting Accuracy Gains.}
The eight SciAgentGym repairs reflect one mismatch in units.
Similarly, seven MedCalc tasks account for 174 of the 392 additional
correct answers. When we exclude those tasks in
Table~\ref{tab:task-sensitivity} in Appendix~\ref{app:host-selector-results},
SciHelix still adds 218 correct answers across 721 tasks (1.01 pp,
95\% interval 0.63--1.41), with gains for all ten selectors.
The gains thus extend beyond these recurring repairs.

\noindent\textbf{Implications for Agents.}
Even with the number of attempts fixed, screening can save calls by
selecting plans that tools can execute directly. On MedCalc, 28 of 93 attempts
need no further call under learned screening, compared with none
under sentence matching. These attempts account for most of the
savings. The value of ranking depends on which partners are available. In
Table~\ref{tab:decision-supervision} in Appendix~\ref{app:representation-ablation},
supervising Compatibility improves development scores, but the
gain does not transfer to held-out workflows.

\noindent\textbf{Limitations and Future Work.}
Repair rates depend on the tasks and resources available to the
agent. As Appendix~\ref{app:data-pool} details, we inspected some tasks
during development. Our comparison across model families also
covers one selector and one repeat. Testing more selectors on unseen
tasks would help establish how well these patterns transfer. Future
work could also explore when to revisit a plan as intermediate
results reveal new gaps.

\section{Conclusion}
\label{sec:conclusion}

SciHelix learns when to extend an agent's existing evidence plan and
which resource can supply a missing input. Across five benchmarks,
the Qwen3.5-9B agent gains 0.88--3.63 percentage points in accuracy
while retaining at least 96.3\% of initially correct answers on each
benchmark. On 67 tasks, the agent corrects errors with heterogeneous
evidence, often across several selectors. Screening also affects
how much it costs to test an addition. At 573 attempts per policy,
learned screening requires 31 fewer calls than sentence matching
while preserving every grade. These results show how agents can build on existing selectors
by identifying and filling gaps in the evidence they already have.

\clearpage
\section*{Impact Statement}

SciHelix can help scientific agents reuse knowledge across collections and
trace intermediate results back to their sources. However, combining
resources can propagate errors from incomplete inputs, incompatible
interfaces, or unreliable references. Since our evaluations cover
benchmark tasks, applications in clinical and other high-stakes settings
should keep sources and intermediate values available for domain experts
to review.

\section*{AI Disclosure Statement}

We used generative AI to assist with coding, language editing, and figure refinement.
We reviewed, revised, and verified all AI-generated content and take full responsibility for the final paper.

\bibliography{references}
\bibliographystyle{icml2027}

\appendix
\raggedbottom
\setlength{\textfloatsep}{14pt plus 2pt minus 2pt}
\setlength{\intextsep}{12pt plus 2pt minus 2pt}
\setlength{\floatsep}{12pt plus 2pt minus 2pt}

\section{Method and Reproducibility}
\label{app:method-details}

\makeatletter
\setlength{\textfloatsep}{11pt plus 1pt minus 1pt}
\setlength{\floatsep}{10pt plus 1pt minus 1pt}
\setlength{\intextsep}{10pt plus 1pt minus 1pt}
\setlength{\@fptop}{0pt}
\setlength{\@fpsep}{12pt plus 2pt}
\setlength{\@fpbot}{0pt plus 1fil}
\makeatother
\subsection{Tasks and Initial Evidence}
\label{app:data-pool}

\paragraph{Task Selection.}
To keep related tasks together, we split each benchmark at the level
specified in Table~\ref{tab:registered-head-splits}. For MedCalc and
GeoMMBench, we group tasks by their public inputs before inspecting
outcomes. For every solver size, we apply the same resizing procedure
to each full image. The SciBench evaluation includes a set of text
questions we inspected previously. For SciAgentGym, we adapt 44
SciAgentBench tasks from seven sets with grading rules. Of these, 21
come from the initial holdout, seven have no match in earlier records,
and 16 have documented prior exposure.

\begin{table}[!htb]
  \centering\footnotesize\setlength{\tabcolsep}{0pt}
  \caption{We group tasks by the unit shown for each benchmark and limit tokens per call for the Qwen3.5-9B agent. SciAgentGym uses a deterministic grader and requires no review call.}
  \label{tab:registered-head-splits}
  \label{tab:registered-run-caps}
  \begin{tabular*}{\columnwidth}{@{}l@{\extracolsep{\fill}}lrrrr@{}}
    \toprule
    Benchmark & Task Unit & Tasks & Select & Solve & Review \\
    \midrule
    SciBench & Source Problem & 102 & 1,536 & 4,096 & 1,024 \\
    DS-1000 & Canonical Problem & 144 & 1,536 & 4,096 & 1,024 \\
    MedCalc & Clinical Case & 178 & 320 & 96 & 1,024 \\
    GeoMMBench & Image Group & 260 & 1,024 & 1,024 & 1,024 \\
    SciAgentGym & Author Task & 44 & 1,024 & 512 & Off \\
    \bottomrule
  \end{tabular*}
\end{table}

\phantomsection
\label{app:selector-interfaces}
\paragraph{Selector Interfaces.}
We normalize publisher names so that we can track sources across
splits. Within each pool, BM25 scores lexical relevance, while BGE
embeds queries and resources with \texttt{bge-small-en-v1.5}~\citep{baai2023bgesmallen}.
RRF combines their rankings~\citep{abdallah2026llmretrievers} and uses
the top result on GeoMMBench. HyDE uses a generated reference in place
of the original query when computing the query embedding.

Once retrieval produces candidates, RankGPT orders a shortlist in
one prompt, while Provence-Rerank scores a shortlist from dense
retrieval and returns whole resources~\citep{chirkova2025provence}.
To cover several needs, SetR-Prompt selects resources jointly~\citep{lee-etal-2025-shifting},
while HippoRAG~2 propagates relevance from passages and selected graph
facts. The two agent-based selectors differ in how they narrow the
search. ReAct sees the first item and performs one search or lookup,
whereas RefTool shortlists groups by retrieval rank before selecting
entries by source and domain~\citep{liu2026reftool}.

\subsection{Training and Supervision}
\label{app:training}

\paragraph{Resource Preparation.}
We combine 12,899 API entries from Matplotlib, NetworkX, pandas,
scikit-learn, and SymPy with 671 public records. These include
GeoAgentBench tools, TheoremQA theorems, SciCode-Verified formulas,
DiscoveryBench and seaborn tables, and SciPy constants. Together,
the 13,570 resources span 11 sources and six knowledge types.

For each source, a script extracts the text and assigns tags for
source, domain, and knowledge type. Separate keyword rules map
documented parameters and return values to 13 role types. For
example, if a tool returns a DataFrame, we assign its output the
role type \emph{tabular data}. These rules recover both input and
output roles for 2,172 resources. To form the splits in
Table~\ref{tab:training-supervision}, we assign all resources from
a given source module to either training or validation.

\begin{table}[htbp]
  \centering
  \caption{We count pretraining pairs by class and report observed routing labels as positive/negative counts. A record can contain several plans, and only observed labels contribute to the loss.}
  \label{tab:training-supervision}
  \footnotesize
  \setlength{\tabcolsep}{0pt}
  \begin{tabular*}{\columnwidth}{@{}l@{\extracolsep{\fill}}rr@{}}
    \toprule
    Encoder Pretraining & Training & Validation \\
    \midrule
    Resources & 12{,}107 & 1{,}463 \\
    Pairs Per Class & 34{,}052 & 2{,}907 \\
    \quad Cross-Type Pairs Per Class & 9{,}082 & 216 \\
    \bottomrule
  \end{tabular*}\par\smallskip
  \scriptsize
  \begin{tabular*}{\columnwidth}{@{}l@{\extracolsep{\fill}}rrrrr@{}}
    \toprule
    Source & Records & Weight & Sufficiency & Necessity & Compatibility \\
    \midrule
    Archive       & 2,210 & 1.00 & 1,449/2,305 & 399/434 & 520/2,364 \\
    Solver Trials & 46    & 0.35 & 25/21       & 0/0     & 0/0 \\
    Extra Trials  & 12    & 0.50 & 9/25        & 0/5     & 4/2 \\
    Tool Trials   & 4     & 0.40 & 0/6         & 4/0     & 4/4 \\
    Constructed   & 145   & 0.15 & 217/146     & 73/144  & 145/73 \\
    \midrule
    \multicolumn{3}{@{}l}{First Update (2,417 Records)} & 1,700/2,503 & 476/583 & 673/2,443 \\
    \multicolumn{3}{@{}l}{Second Update (17 Added)} & 18/20 & 2/3 & 12/15 \\
    \bottomrule
  \end{tabular*}
\end{table}

\paragraph{Pair Construction.}
For each resource that produces an output, we sample potential
consumers of that output from other sources. We group these consumers
by whether they share the producer's knowledge type and balance
positive and negative pairs within each group, drawing up to twelve
per label. A match between role types provides approximate supervision
because the resources can still differ in units, axes, or conventions.

\paragraph{Semantic--Role Encoder.}
We project a 384-dimensional text embedding from the frozen
\texttt{bge-small-en-v1.5} model and two multi-hot role vectors into three
512-dimensional tokens. The role tokens share a projection, but each token
has its own learned identifier. Four Transformer layers process these
tokens using eight attention heads each, GELU, a 1,024-dimensional
feed-forward layer, and dropout of 0.08. The encoder returns a normalized
384-dimensional semantic vector and two normalized 96-dimensional vectors
for input and output roles.

\paragraph{Pretraining.}
The semantic loss is one minus the cosine similarity to the frozen text
embedding, while the role loss combines two binary cross-entropy terms.
For recovery, we mask each role vector independently with probability 0.70
and predict observed labels on masked vectors. For pair prediction, the
logit is 12 times the dot product of the producer's output vector and the
consumer's input vector. With \(\alpha=\beta=0.45\), we train for six
epochs with AdamW at a learning rate of $4.5\times10^{-4}$, weight decay
of 0.03, and seed 17172. We then freeze the checkpoint with the lowest
validation loss on held-out modules.

\paragraph{Training Labels.}
We hold the seed and limits fixed when we retry the initial plan,
remove or replace an addition, or substitute a strong single resource.
For example, a MedCalc extension may supply the required input and
yield a correct answer. If a retry also succeeds, however, the
Necessity label is negative. The plan's grade still supervises
Sufficiency, while the link between the supplied value and the
required input determines the Compatibility label. We record checked
executions separately from model replies and mask labels that depend
on missing or truncated outcomes.

\paragraph{Plan Features.}
Of the 38 features in \(\phi(q,S)\), ten measure semantic relevance
through six text similarities and four measures of word overlap.
Another 19 describe roles and constraints. Of these, two count task
roles, two compare the task with the first and last resources, four
describe adjacent links, five measure required inputs and their
coverage, and six encode layout, link, and comparison constraints.
The remaining nine describe task and plan size (five) and resource
tags (four). Sufficiency pairs \(\phi(q,S)\) with zeros, while the
other heads pair \(\phi_0\) with the change \(\Delta\phi_k\) that
results from adding \(k\).

\paragraph{Few-Shot Routing Training.}
The network standardizes the 76 inputs using training statistics and
passes them through a 16-unit GELU layer shared by the three heads. Before
applying the sigmoid, it subtracts a fixed offset from each logit. For
Sufficiency, Necessity, and Compatibility, the offsets are \(0.763216\),
\(-0.561484\), and \(0.328428\), respectively. We weight binary
cross-entropy on observed labels by 1 for Sufficiency, 0.25 for Necessity,
and 0.5 for Compatibility. Within each head, we balance the observed
classes and weight tasks and datasets to limit the influence of repeated
trials.

To teach Compatibility to rank additions for the same task, we
also compare candidates with known labels. Let \(M\) denote this
set, \(P\) its compatible subset, and \(z_{\mathrm{comp}}(k)\) the
logit for candidate \(k\). When both labels occur, we increase the
probability assigned to compatible partners by minimizing
\[
  \mathcal{L}_{\mathrm{rank}}=-\log\frac{\sum_{k\in P}\exp z_{\mathrm{comp}}(k)}
                  {\sum_{k\in M}\exp z_{\mathrm{comp}}(k)}.
\]
For each source, we add this term to the weighted classification loss.
To limit changes to earlier predictions, we also penalize the mean
squared change from the archived logits with a coefficient of 2.

\paragraph{Routing Updates.}
Starting from the standalone selector, we apply the source weights in
Table~\ref{tab:training-supervision} to 2,417 records from 314 task
groups. The archive supplies 399 of 476 positive Necessity labels, while
the 46 solver trials supervise only Sufficiency. After 60 AdamW steps, we
add 17 records from 15 groups for another 36 steps. We average new losses
over modes within each dataset and then over datasets, retaining the
earlier classification loss with weight 0.4 and anchoring logits to the
first update. Both updates use a learning rate of \(9\times10^{-4}\) and
weight decay of 0.03. With the encoder frozen, only the 1,283 routing
parameters change.

\subsection{Inference and Evaluation Protocols}
\label{app:inference-protocol}

\paragraph{Frozen Models.}
Both modes in Section~\ref{sec:scihelix-inference} share the pretrained
semantic--role encoder and the benchmark grader. For SciBench and DS-1000,
we use the original heads for standalone selection and the first update
for augmentation. For MedCalc, GeoMMBench, and SciAgentGym, both modes use
the heads trained on the expanded set. In every case, we freeze the heads
before evaluation.

\paragraph{Decoding and Evidence Limits.}
For the calls in Table~\ref{tab:registered-run-caps}, we sample at
temperature 0.2 with seeds 620113, 620131, and 620147, except on
GeoMMBench, where we use the original images and greedy decoding
with repeat identifiers 77201, 77213, and 77237. We limit initial
and standalone plans to 4,200 characters on MedCalc and GeoMMBench
and 5,200 on SciAgentGym. On all three, extended plans allow 8,400
characters and preserve the original evidence in order. When an
extension adds several resources, we compute \(\Delta\phi_k\) once
for the entire sequence in Algorithm~\ref{alg:evidence-routing}.

\begin{algorithm}[!htb]
\caption{Extending an Existing Evidence Plan}
\label{alg:evidence-routing}
\footnotesize
\begin{algorithmic}[1]
\STATE Receive task \(q\), plan \(S_0\), and answer \(y_0\).
\IF{the task and plan already meet the requirement}
  \STATE \textbf{return} \(y_0\)
\ELSIF{the requirement is uncertain and
         \(p_{\mathrm{suf}}(S_0)\ge\tau_{\mathrm{suf}}\)}
  \STATE \textbf{return} \(y_0\)
\ENDIF
\STATE Form extensions of \(S_0\) that fit the remaining budget.
\IF{the public inputs identify one verified completion}
  \STATE Use that completion as \(S^\star\).
\ELSE
  \STATE Discard heterogeneous \(S_k\) if \(p_{\mathrm{nec}}(S_k)<\tau_{\mathrm{nec}}\).
  \STATE Rank all remaining plans by \(p_{\mathrm{comp}}(S_k)\).
  \STATE If there is no unique winner, \textbf{return} \(y_0\).
  \STATE Set \(S^\star\) to the winning plan.
\ENDIF
\STATE Run the selected plan when executable.
\STATE If its final result passes the checks, \textbf{return} the result.
\STATE If revision is unavailable, \textbf{return} \(y_0\).
\STATE Ask the host to solve \(q\) with \(S^\star\) once.
\STATE \textbf{return} the revision if review accepts it, else \(y_0\).
\end{algorithmic}
\end{algorithm}

\paragraph{Decision Thresholds.}
Sufficiency and Necessity both default to thresholds of 0.50, though the
agent bypasses Sufficiency when it knows an input is missing. In the
separate BGE replay described in Appendix~\ref{app:shared-delivery-details}, the
frozen router uses 0.76289 and 0.17172, respectively, rounded to five
decimals. For the SciBench and DS-1000 controls, the agent starts with up
to three resources and 4,200 characters, then may add one resource and
request one revision and one review.

\paragraph{Executable Evidence.}
On MedCalc, Run Plan uses public calculator inputs. If the plan
lacks both a formula and a resource that supplies a missing input,
the agent can add them together. We normalize answers identically
across comparisons. On SciAgentGym, each task set has a fixed pool,
and the host can make up to four tool calls and fall back to the
solver once. The agent can submit a checked result directly if it
combines evidence from different sources. Otherwise, it keeps the
original answer. A deterministic grader checks the outputs without
a Model Review call.

\paragraph{Matching and Cost.}
We match runs by task, selector, repeat, and initial evidence and record
the solver, pool, prompts, replies, and grader. We reuse replies only
for identical messages, solvers, and decoding settings. The token count
includes all inputs and outputs, even for reused replies, rejected
proposals, and reviews.

\paragraph{Paired Measures.}
We grade all required outputs jointly. For $N$ completed pairs,
let $C_0$ count initially correct answers, $R$ repairs, and $H$
regressions. The corresponding measures are
\[
  \begin{gathered}
    \mathrm{Repair}=\frac{R}{N-C_0},\qquad
    \mathrm{Retention}=1-\frac{H}{C_0},\\
    \Delta\mathrm{Acc}=\frac{R-H}{N}.
  \end{gathered}
\]
We compute gains in percentage points as \(100\,\Delta\mathrm{Acc}\) from
the original counts, since rounding the two accuracies first can change
their displayed difference. We omit rates with empty denominators.
For coverage, we count each repaired task once across all runs.

\section{Detailed Results for the Research Questions}
\label{app:full-results}

\subsection{Accuracy, Retention, and Cost (RQ1)}
\label{app:host-selector-results}

\label{app:selector-flips}
\label{app:family-breadth}
\phantomsection\label{app:standalone-repeats}
\paragraph{Repairs by Selector and Task.}
Table~\ref{tab:selector-flips} counts a task as repaired if at least
one initial error is corrected. Figure~\ref{fig:family-coverage}
counts a task as improved only if the agent gives more correct
answers overall. On DS-1000, for instance, every selector repairs
more errors than it introduces, yet only 43 of the 53 repaired
tasks improve overall. The five most frequently repaired tasks
account for 29.3\% of repairs on DS-1000, compared with 70.6\% on
MedCalc, where the 18 repairs with BGE span seven tasks. On
GeoMMBench, all three greedy runs agree. Consequently, with
RankGPT the agent gains nine correct answers on three tasks and
loses 15 on five others.

\begin{table}[!htb]
  \centering\footnotesize
  \setlength{\tabcolsep}{0.5pt}\renewcommand{\arraystretch}{1.10}
  \caption{Each selector entry gives repairs and regressions, followed by the number of distinct repaired tasks in parentheses. We report the median repairs per repaired task and the share on the five most frequently repaired tasks. Gain intervals use a 95\% task bootstrap. The standalone results cover three runs.}
  \label{tab:standalone-repeats}
  \label{tab:selector-flips}
  \label{tab:family-breadth}
  \fontsize{8}{9.45}\selectfont
  \begin{tabular*}{\columnwidth}{@{\extracolsep{\fill}}lrrrrr@{}}
    \toprule
    Selector & \scriptsize SciBench & \scriptsize DS-1000 & \scriptsize MedCalc
      & \scriptsize\shortstack[r]{GeoMM\\Bench} & \scriptsize\shortstack[r]{SciAgent\\Gym} \\
    \midrule
    BM25 & 0/0 (0) & 11/7 (6) & 17/0 (6) & 3/6 (1) & 8/0 (3) \\
    BGE & 4/1 (2) & 12/5 (8) & 18/0 (7) & 21/3 (7) & 5/0 (2) \\
    RRF & 5/0 (3) & 12/7 (10) & 14/0 (5) & 21/3 (7) & 2/0 (1) \\
    HyDE & 5/0 (4) & 11/5 (9) & 18/0 (7) & 15/9 (5) & 3/0 (2) \\
    RankGPT & 5/0 (3) & 16/4 (11) & 19/0 (7) & 9/15 (3) & 0/0 (0) \\
    SetR-Prompt & 1/0 (1) & 11/6 (9) & 21/0 (11) & 12/3 (4) & 3/0 (2) \\
    HippoRAG~2 & 2/1 (2) & 6/3 (6) & 18/0 (7) & 15/3 (5) & 1/0 (1) \\
    ReAct & 3/0 (1) & 13/5 (12) & 17/0 (7) & 12/3 (4) & 0/0 (0) \\
    RefTool & 2/0 (2) & 14/5 (11) & 19/0 (7) & 18/6 (6) & 0/0 (0) \\
    Provence-Rerank & 4/1 (3) & 17/6 (13) & 33/0 (12) & 6/12 (2) & 9/0 (3) \\
    \midrule
\multicolumn{6}{@{}l}{\emph{Across Ten Selectors}} \\
    Median Repairs & 2 & 2 & 18.5 & 3 & 3 \\
    Top Five (\%) & 87.1 & 29.3 & 70.6 & 38.6 & 83.9 \\
    Gain CI (pp) & {\scriptsize 0.10--2.29} & {\scriptsize 0.67--2.64}
      & {\scriptsize 3.09--4.18} & {\scriptsize 0.19--1.65} & {\scriptsize 0.76--4.32} \\
    \midrule
    \multicolumn{6}{@{}l}{\emph{Standalone Selection}} \\
    Always Correct & 49 & 40 & 57 & 143 & 19 \\
    Variable Grades & 25 & 20 & 27 & 0 & 5 \\
    Min. Accuracy (\%) & 55.88 & 33.33 & 35.96 & 55.00 & 45.45 \\
    Max. Accuracy (\%) & 61.76 & 35.42 & 41.01 & 55.00 & 50.00 \\
    Mean Tokens & 969 & 951 & 1,586 & 822 & 593 \\
    \bottomrule
  \end{tabular*}
\end{table}

\paragraph{Variation Across Tasks and Runs.}
In standalone mode, grades vary across repeats on up to 27 tasks
per benchmark, while greedy decoding on GeoMMBench gives identical grades.
For augmentation, we resample whole tasks with all 30 pairs intact for the gain
intervals, stratifying by benchmark and public input group. Stratifying
only by benchmark widens the pooled 95\% interval from 1.41--2.21 to
1.13--2.54 pp. For Figure~\ref{fig:repair-recurrence}, we resample the
110 repaired tasks within benchmarks. Both analyses use 30,000 draws
and seed 81424392.

\paragraph{Sensitivity to Task Composition.}
Table~\ref{tab:task-sensitivity} omits each benchmark in turn and
recomputes the intervals on the remaining tasks. We also exclude the
seven MedCalc tasks with complete Devine inputs and the two benchmarks
with previously inspected tasks identified in Appendix~\ref{app:data-pool}.
With both exclusions, all ten selectors still improve overall and the
pooled gain is 0.92 pp.

\begin{table}[!htb]
  \centering\footnotesize
  \setlength{\tabcolsep}{0pt}\renewcommand{\arraystretch}{1.08}
  \caption{After each exclusion, we report how many tasks remain, how many additional answers are correct, and how much accuracy improves (pp). Intervals come from a 95\% task bootstrap.}
  \label{tab:task-sensitivity}
  \begin{tabular*}{\columnwidth}{@{}l@{\extracolsep{\fill}}rrrr@{}}
    \toprule
    Exclusion & Tasks & \shortstack[r]{More\\Correct} & Gain & 95\% Interval \\
    \midrule
    All Included & 728 & +392 & +1.79 & [1.41, 2.21] \\
    \midrule
    SciBench & 626 & +364 & +1.94 & [1.52, 2.37] \\
    DS-1000 & 584 & +322 & +1.84 & [1.42, 2.30] \\
    MedCalc & 550 & +198 & +1.20 & [0.72, 1.72] \\
    GeoMMBench & 468 & +323 & +2.30 & [1.85, 2.81] \\
    SciAgentGym & 684 & +361 & +1.76 & [1.36, 2.18] \\
    \midrule
    Seven Devine Tasks & 721 & +218 & +1.01 & [0.63, 1.41] \\
    SciBench + SciAgentGym & 582 & +333 & +1.91 & [1.48, 2.35] \\
    Both Exclusions & 575 & +159 & +0.92 & [0.51, 1.36] \\
    \bottomrule
  \end{tabular*}
\end{table}

\phantomsection\label{app:full-panel-cost}

\paragraph{Inference Costs.}
Table~\ref{tab:full-panel-cost} separates how often the agent uses
extra tokens from how many it uses on those runs. On GeoMMBench,
the 90th percentile is more than twice the median. On DS-1000,
even the median exceeds the 90th percentile on GeoMMBench, largely
because of the cost of testing proposals that the agent later rejects.

\begin{table}[!htb]
  \centering\footnotesize\setlength{\tabcolsep}{0.7pt}
  \caption{We average the extra tokens spent on rejected and adopted proposals over all runs of the 9B agent. Initial errors supply the denominators for Table~\ref{tab:heterogeneous-repairs}. The last row divides total extra tokens by the difference between repairs and regressions.}
  \label{tab:full-panel-cost}
  \label{tab:cost-by-routing-outcome}
  \begin{tabular*}{\columnwidth}{@{}l@{\extracolsep{\fill}}rrrrr@{}}
    \toprule
    Measure & \scriptsize SciBench & \scriptsize DS-1000 & \scriptsize MedCalc &
      \scriptsize\shortstack[r]{GeoMM\\Bench} & \scriptsize\shortstack[r]{SciAgent\\Gym} \\
    \midrule
    Initial Errors & 1,372 & 2,886 & 3,356 & 3,345 & 460 \\
    \midrule
    \multicolumn{6}{@{}l}{\emph{Runs By Decision}} \\
    Kept Early & 1,976 & 619 & 5,110 & 3,891 & 1,276 \\
    Rejected & 1,031 & 2,578 & 0 & 3,597 & 1 \\
    Adopted & 53 & 1,123 & 230 & 312 & 43 \\
    \quad Heterogeneous & 37 & 349 & 225 & 294 & 43 \\
    \addlinespace[2pt]
    \multicolumn{6}{@{}l}{\emph{Runs With Extra Tokens}} \\
    Runs & 1,052 & 3,701 & 230 & 3,909 & 1 \\
    Median & 2,564.5 & 3,416 & 2,155 & 1,109 & 725 \\
    90th Percentile & 4,659 & 4,666 & 2,662 & 2,256 & 725 \\
    \addlinespace[2pt]
    \multicolumn{6}{@{}l}{\emph{Mean Extra Tokens Per Run}} \\
    Rejected & 987.51 & 1,674.43 & 0.00 & 557.72 & 0.55 \\
    Adopted & 19.65 & 1,076.20 & 89.20 & 103.02 & 0.00 \\
    \midrule
    \multicolumn{6}{@{}l}{\emph{Tokens Per Additional Correct Answer}} \\
    All Paths & 110,068 & 169,754 & 2,455 & 74,692 & 23 \\
    \bottomrule
  \end{tabular*}
\end{table}

\paragraph{Budget and Review.}
\phantomsection\label{app:evidence-allowance}
Increasing the MedCalc evidence limit from 4,200 to 8,400 characters
allows the agent to try 44 more proposals and raises the repair rate
from 4.71\% to 5.78\%. In a separate SciBench replay, we hold
proposals fixed across ten selectors. Skipping Model Review saves
21.1\% of tokens but changes 33 correct answers to incorrect ones
and 26 incorrect answers to correct ones.

\subsection{Component Contributions (RQ2)}
\label{app:decision-ablation}

To isolate the effect of each component in Figure~\ref{fig:stage-ablation},
we hold the task, initial BGE plan, answer, candidates, and budget fixed.
We match calls as described in Appendix~\ref{app:inference-protocol}
and complete missing calls with the original 9B model. For this first
run, we use seed 620113 and identify the GeoMMBench run by 77201.
To obtain 95\% intervals, we resample tasks within benchmarks
30,000 times with seed 81424392.

\begin{table}[!htb]
  \centering\footnotesize
  \setlength{\tabcolsep}{0pt}\renewcommand{\arraystretch}{1.06}
  \caption{In the first run with BGE, the 9B agent answers 348 of 728 tasks correctly before applying SciHelix. Tries count attempted extensions, and losses count regressions. Token totals include the initial answer.}
  \label{tab:native-routing}
  \begin{tabular*}{\columnwidth}{@{}l@{\extracolsep{\fill}}rrrrr@{}}
    \toprule
    Policy & Tries & Repairs & Losses & Correct & Tokens \\
    \midrule
    \multicolumn{6}{@{}l}{\emph{Feature and Routing Controls}} \\
    Full SciHelix      & 329 & 21 & 4 & 365 & 1,615,816 \\
    No Semantic Scores & 99  & 8  & 1 & 355 & 1,063,320 \\
    No Role Scores     & 242 & 13 & 2 & 359 & 1,494,084 \\
    Sufficiency Off    & 481 & 25 & 7 & 366 & 1,883,026 \\
    Necessity Off      & 360 & 22 & 6 & 364 & 1,677,557 \\
    Screen Then BGE    & 329 & 19 & 4 & 363 & 1,586,161 \\
    \midrule
    \multicolumn{6}{@{}l}{\emph{Same Number of Attempts as Full}} \\
    Similarity Cutoff  & 329 & 22 & 5 & 365 & 1,621,022 \\
    Random Selection & 329 & 20.3 & 5.6 & 362.7 & 1,606,934 \\
    \bottomrule
  \end{tabular*}
\end{table}

\paragraph{Attempts Avoided.}
Sufficiency rules out 152 attempts in Table~\ref{tab:native-routing}.
Of these, 145 would have consumed 249,113 tokens without changing a
grade, four would have repaired errors, and three would have introduced
errors. Taken together, these decisions save 14.2\% of tokens (95\%
interval 12.0--16.5\%) and change accuracy by $-0.14$ pp
($[-0.82,0.55]$).

To compare policies at the same number of attempts, we bypass
Sufficiency and retain ten fixed attempts. We allocate the remaining
attempts by BGE similarity or uniform sampling, selecting 41 of 85
on SciBench, 131 of 139 on DS-1000, and 147 of 247 on GeoMMBench.
For random selection, we report expected counts and cost. Learned
screening and the similarity cutoff each solve 365 tasks, but each
solves four that the other misses.

\paragraph{Role Scores and Partner Choice.}
Restoring Role Scores raises accuracy by 0.82 pp overall
($[-0.27,2.06]$), with four more correct answers on GeoMMBench and
two on SciAgentGym. On DS-1000, each variant solves three tasks the
other misses. To isolate partner choice, the Screen Then BGE policy
replaces Compatibility with BGE ranking on the same 329 attempts.
Ten answers pass only with Compatibility and eight only with BGE
($+0.27$ pp, $[-0.82,1.37]$). Of these, seven and five, respectively,
correct an initial error.

\paragraph{Execution and Submission.}
On SciAgentGym, bypassing Necessity raises the number of correct
answers from 31 to 33 and tool calls from four to twelve at the same
model cost. On MedCalc, we separately test the effects of supplying
the input and submitting the checked value. Across three BGE runs,
224 of 534 answers pass with SciHelix, compared with 206 when we
remove the input link and 210 when we submit the saved solver reply
in place of the checked value. Both controls keep the original answer
when no saved proposal is available.

\paragraph{Separating Screening from Ranking.}
\phantomsection\label{app:shared-delivery-details}
For the separate replay in Table~\ref{tab:fixed-partner}, we use one
frozen router and seed 620113 across benchmarks. All policies share
the same initial answers, candidates, solver, budget, and delivery
rules within this replay. Of 728 tasks, 35 lack candidates
and four already have a checked result. Always Try tests the top BGE
candidate on all 689 remaining tasks. Learned screening tests that
same candidate whenever any extension passes. We then fix the 573
attempted tasks and vary only how the agent ranks eligible candidates.

\begin{table}[!htb]
  \centering\footnotesize
  \setlength{\tabcolsep}{0pt}\renewcommand{\arraystretch}{1.0}
  \caption{In this separate replay, the 9B agent initially solves 346 of 728 tasks. The first six policies yield identical grades. Boldface marks the fewest additional solver and review calls and the lowest total token use among those policies.}
  \label{tab:fixed-partner}
  \begin{tabular*}{\columnwidth}{@{}l@{\extracolsep{\fill}}rrrc@{}}
    \toprule
    Policy & Tries & Calls & Tokens & Repairs / Losses \\
    \midrule
    \multicolumn{4}{@{}l}{\emph{Same Candidate, Different Screening Rules}} & \\
    \cmidrule(lr){5-5}
    Always Try             & 689 & 928 & 2,336,996 & \\
    Sufficiency Only       & 609 & 819 & 2,147,451 & \\
    Question Similarity    & 573 & 816 & 2,142,561 &
      \raisebox{-0.5\normalbaselineskip}[0pt][0pt]{7 / 1} \\
    Sentence Similarity    & 573 & 815 & 2,147,789 & \\
    Learned Screening      & 573 & \textbf{784} & \textbf{2,079,896} & \\
    \quad No Role Scores   & 668 & 899 & 2,297,288 & \\
    \cmidrule(lr){5-5}
    \quad No Semantic Scores & 311 & 367 & 1,379,776 & 5 / 1 \\
    \midrule
    \multicolumn{5}{@{}l}{\emph{Same Attempts, Different Partner Rankings}} \\
    BGE Ranking            & 573 & 784 & 2,081,998 & 10 / 1 \\
    Compatibility          & 573 & 800 & 2,136,391 & 8 / 0 \\
    \bottomrule
  \end{tabular*}
\end{table}

\paragraph{Calls at Equal Attempt Counts.}
To match the attempt count within each benchmark, we rank tasks by
the mean BGE similarity of additions to the question or its best
matching sentence. We discount each sentence by half its highest
similarity to the initial evidence and break ties by task identifier.
We rerank tasks in 20,000 bootstrap draws within benchmarks (seed 91461).

Because tools can complete an attempt without a model call, policies
that try the same number of additions can still incur different costs.
Of the 67,893 tokens that learned screening saves over sentence matching
(3.16\%, 95\% interval 1.47--4.49\%), 66,424 come from MedCalc.
With the candidate fixed, restoring Role Scores saves 115 calls and
9.5\% of tokens (7.5--11.4\%) without changing any grades, while
removing Semantic Scores costs two repairs.

\paragraph{From Partner Choice to Final Grade.}
Compatibility and BGE choose different extensions on 471 of the
573 attempted tasks, yet only five final grades differ. On DS-1000,
for example, the first choice changes on 115 tasks, but the agent
submits a different answer only once and its grade stays the same.
All five grade changes occur on GeoMMBench, where two answers pass
only with Compatibility and three only with BGE.

To determine when a better choice could help, we examine the 1,627
graded candidates among 6,954 eligible ones. Of the 302 initially
incorrect answers for which the agent tries an addition, 13 have a
recorded repair. Every candidate fails on 11 tasks. On the remaining
278 tasks, we observe no repair but lack grades for some candidates,
so 13 is a lower bound. Seven of the 13 tasks have both a passing
and a failing candidate on record, five on GeoMMBench and one each
on SciBench and SciAgentGym.

On these seven tasks, both rankings repair one error, Compatibility
alone repairs one, BGE alone repairs three, and neither repairs two.
However, Compatibility preserves all four correct answers at risk,
while BGE preserves three. This explains why the two additional
repairs under BGE yield only one more correct answer.

Across the entire replay, the full router and Always Try solve 349
tasks in common. The agent solves five tasks only with learned
routing and three only with Always Try. The resulting accuracy gain
over Always Try is 0.27 pp ($[-0.41,1.10]$), and token use falls by
8.6\% (6.1--11.0\%).

\subsection{How Heterogeneous Evidence Contributes (RQ3)}
\label{app:composition-audit}

\paragraph{Identifying Complementary Resources.}
For each of the 1,761 adopted revisions in
Table~\ref{tab:scihelix-main-results}, we check whether the record shows
one resource supplying an input to another. If so, we compare the linked
resources, at least one of which was added. Otherwise, we compare
additions with initial resources wherever both tags are known. An addition
can differ from one resource in source and from another in domain. A
format change or an empty initial plan can leave no comparable pair.

Table~\ref{tab:adopted-crossings} groups the 948 heterogeneous revisions
by the exact combination of differences. Repairs with a documented
link span two SciBench tasks, seven MedCalc tasks, and eight
SciAgentGym tasks. Only SciBench and MedCalc have links across all
three dimensions. For two of the 31 linked repairs on SciAgentGym,
the agent fails when it retries the plan, removes the addition, or
substitutes another resource.

\paragraph{What the Agent Adds.}
Across the ten MedCalc selectors, 174 of 194 repairs link a formula to an
input supplier. The agent adds the supplier in 117 runs, the formula in
six, and both in 51. In the other 20 repairs, a new formula uses public
inputs directly. Fifteen of these cross domains and five lack a comparable
resource pair. Across all repairs, the solver's own reply passes in 32
runs, while Submit Result delivers the checked value in the remaining 162.

DS-1000 and GeoMMBench records identify resource differences but
do not trace the values passed between resources. The grader in
Figure~\ref{fig:repair-evidence}(b) checks only the final option.
Appendix~\ref{app:case-studies} tests the effect of removing each
resource on a separate stereo task.

\begin{table}[!htb]
  \centering
  \footnotesize
  \setlength{\tabcolsep}{4pt}
  \caption{We group the 9B agent's adopted revisions by how the resources differ. Each revision appears once under the exact combination of observed differences.}
  \label{tab:adopted-crossings}
  \begin{tabular*}{\columnwidth}{@{}l@{\extracolsep{\fill}}rrr@{}}
    \toprule
    Dimensions & Adoptions & Repairs & Regressions \\
    \midrule
    \multicolumn{4}{@{}l}{\textit{Documented Output--Input Link}} \\
    \quad Source & 9 & 7 & 0 \\
    \quad Source, Domain & 34 & 24 & 0 \\
    \quad Source, Domain, Type & 222 & 176 & 1 \\
    \addlinespace[2pt]
    \multicolumn{4}{@{}l}{\textit{Tag Differences Only}} \\
    \quad Domain & 16 & 15 & 0 \\
    \quad Type & 1 & 1 & 0 \\
    \quad Source, Domain & 351 & 27 & 15 \\
    \quad Source, Type & 3 & 0 & 0 \\
    \quad Domain, Type & 3 & 0 & 1 \\
    \quad Source, Domain, Type & 309 & 141 & 63 \\
    \addlinespace[2pt]
    \multicolumn{4}{@{}l}{\textit{Other Revisions}} \\
    \quad No Recorded Difference & 776 & 99 & 39 \\
    \quad No Comparable Pair & 37 & 21 & 0 \\
    \midrule
    All Revisions & 1,761 & 511 & 119 \\
    \bottomrule
  \end{tabular*}
\end{table}

\paragraph{When the Task Supplies the Inputs.}
We group tasks in Table~\ref{tab:opportunity-strata} using only
public inputs. Outside the 12 Devine tasks, the agent corrects an
initial error in 20 of 4,980 MedCalc runs. On GeoMMBench, the
distinction is less pronounced. Accuracy rises by 1.25 pp on tasks
flagged for a possible evidence gap and by 0.82 pp on the remaining
tasks. The difference of 0.43 pp has a 95\% task bootstrap interval
of $[-1.59,3.07]$ pp.

\begin{table}[!htb]
  \centering\footnotesize\setlength{\tabcolsep}{2pt}
  \caption{We group tasks using public information and compare correct answer counts on the same runs before and after applying SciHelix.}
  \label{tab:opportunity-strata}
  \begin{tabular*}{\columnwidth}{@{}l@{\extracolsep{\fill}}rrr@{}}
    \toprule
    Stratum & Tasks & Pairs & Correct Answers \\
    \midrule
    \multicolumn{4}{@{}l}{MedCalc} \\
    Devine, Complete Inputs   & 7   & 210   & $36 \to 210$ \\
    Devine, Incomplete Inputs & 5   & 150   & $47 \to 47$ \\
    Other Tasks               & 166 & 4,980 & $1{,}901 \to 1{,}921$ \\
    \addlinespace
    \multicolumn{4}{@{}l}{GeoMMBench} \\
    Potential Evidence Gap & 40  & 1,200 & $633 \to 648$ \\
    Other Tasks       & 220 & 6,600 & $3{,}822 \to 3{,}876$ \\
    \bottomrule
  \end{tabular*}
\end{table}

\section{Extended Experiments}
\label{app:extended-experiments}

\subsection{Gains Across Solver Sizes}
\label{app:backbone-scale}

To explain how solver size affects the gains in
Table~\ref{tab:size-robustness}, we compare the 4B and 27B results in
Table~\ref{tab:backbone-scale} with the 9B results in
Table~\ref{tab:selector-flips}. On GeoMMBench, the 27B agent repairs
18 more errors than the 9B agent but introduces 30 more regressions,
so its accuracy gain is smaller. On MedCalc, the 4B and 27B agents
each repair 224 errors without a regression.

\begin{table}[!htb]
  \centering\renewcommand{\arraystretch}{1.16}
  \scriptsize
  \setlength{\tabcolsep}{0pt}
  \caption{We evaluate the Qwen3.5-4B and 27B agents on the same tasks as the 9B agent in Table~\ref{tab:scihelix-main-results}. Each block lists initial errors, repairs and regressions, followed by final accuracy and repair rate in percent.}
  \label{tab:backbone-scale}
  \begin{tabular*}{\columnwidth}{@{}l@{\extracolsep{\fill}}rrrr@{\hspace{6pt}}rrrr@{}}
\toprule
& \multicolumn{4}{c}{4B} & \multicolumn{4}{c}{27B} \\
\cmidrule(lr){2-5}\cmidrule(l){6-9}
Benchmark & Errors & \shortstack[r]{Fixed /\\Lost} & Acc. & Repair & Errors & \shortstack[r]{Fixed /\\Lost} & Acc. & Repair \\
\midrule
SciBench & 1,605 & 38/4 & 48.66 & 2.37 & 999 & 9/2 & 67.58 & 0.90 \\
DS-1000 & 3,311 & 104/22 & 25.25 & 3.14 & 2,260 & 105/55 & 48.84 & 4.65 \\
MedCalc & 3,693 & 224/0 & 35.04 & 6.07 & 3,055 & 224/0 & 46.99 & 7.33 \\
GeoMMBench & 4,317 & 369/210 & 46.69 & 8.55 & 2,586 & 150/93 & 67.58 & 5.80 \\
SciAgentGym & 430 & 40/0 & 70.45 & 9.30 & 326 & 28/0 & 77.42 & 8.59 \\
\bottomrule
\end{tabular*}

\end{table}

\paragraph{Evidence Limits.}
For the 27B agent, we raise the evidence limit from 4,200 to 8,400
characters for the extended plan in 573 SciBench and 1,212 DS-1000
pairs. To test whether the extra space accounts for the gain, we
limit both plans to 4,200 characters in a comparison across nine
selectors. SciHelix still improves accuracy at all three model sizes
on both benchmarks.

\paragraph{Repair Coverage.}
On SciAgentGym, the 4B agent repairs 40 errors across 11 tasks,
whereas the 27B agent repairs 28 errors across six tasks. Both
agents retain all initially correct answers, so the difference in
their accuracy gains reflects the number of errors they repair.

\subsection{Transfer Across Solver Families}
\label{app:solver-family-transfer}

To isolate the choice of solver, we hold the BGE plan, grader,
encoder, routing heads, and MedCalc normalization fixed for each of
the 728 tasks. We run the 4-bit instruction-tuned version of Gemma 4
12B~\cite{gemmateam2026gemma4} with the seeds from the first
Qwen3.5-9B run. For DeepSeek-V4.1-Flash-1017~\cite{deepseek2026flash},
we disable thinking and leave the seed unspecified. All three agents
use temperature 0 on GeoMMBench and 0.2 elsewhere.

\paragraph{Answer Review.}
After inspecting Gemma's errors, we applied two additional checks to
the saved replies of all three agents. We accepted shortened citations
that uniquely identified the SciBench equation and kept the original
DS-1000 code if a revision replaced a loaded input with a fixed
example. The checks changed only Gemma's grades. It gained one repair
on SciBench and avoided one regression on DS-1000, having previously
shown no accuracy gain on either benchmark.

\begin{table}[!htb]
  \centering
  \caption{For one run per task with BGE, we report each agent's accuracy before and after applying SciHelix (\%), followed by repairs and regressions. Table~\ref{tab:size-robustness} gives the corresponding gains.}

  \label{tab:gemma-transfer}

  \footnotesize
  \setlength{\tabcolsep}{0pt}
  \newcommand{\transfercell}[4]{%
    \begin{tabular}[t]{@{}c@{}}#1$\to$#2\\(#3/#4)\end{tabular}}
  \begin{tabular*}{\columnwidth}{@{}l@{\extracolsep{\fill}}ccc@{}}
    \toprule
    Benchmark & Qwen3.5-9B & Gemma 4 12B & DeepSeek Flash \\
    \midrule
    SciBench & \transfercell{54.90}{55.88}{1}{0} & \transfercell{61.76}{62.75}{1}{0} & \transfercell{65.69}{69.61}{4}{0} \\[2pt]
    DS-1000 & \transfercell{35.42}{36.81}{5}{3} & \transfercell{47.22}{47.92}{3}{2} & \transfercell{70.14}{72.92}{5}{1} \\[2pt]
    MedCalc & \transfercell{37.08}{40.45}{6}{0} & \transfercell{38.76}{42.13}{6}{0} & \transfercell{54.49}{56.74}{4}{0} \\[2pt]
    GeoMMBench & \transfercell{56.15}{58.46}{7}{1} & \transfercell{60.00}{60.38}{6}{5} & \transfercell{67.69}{68.46}{3}{1} \\[2pt]
    SciAgentGym & \transfercell{65.91}{70.45}{2}{0} & \transfercell{63.64}{68.18}{2}{0} & \transfercell{77.27}{79.55}{1}{0} \\[2pt]
    \midrule
    \textbf{Pooled} & \transfercell{47.80}{50.14}{21}{4} & \transfercell{52.75}{54.26}{18}{7} & \transfercell{65.25}{67.31}{17}{2} \\[2pt]

    \bottomrule
  \end{tabular*}
\end{table}

\paragraph{Shared Repairs.}
All three agents correct six of the same errors under the checks
used for Table~\ref{tab:gemma-transfer}. Four occur on MedCalc and
one each on DS-1000 and SciAgentGym. On the SciAgentGym task in
Figure~\ref{fig:documented-handoffs}(c), removing the NumPy tool
prevents all three agents from obtaining the correct answer.

\subsection{Evidence Routing in Controlled Workflows}
\label{app:representation-ablation}

\paragraph{Paired Inputs.}
To test whether the agent responds to a missing input, we run each
workflow twice. In one version, a procedure must supply a value to a
formula, while in the other the task gives the value directly. We
count a joint success when the agent solves the first version and
keeps the initial plan on the second. We use 81 development workflows
from 41 tasks and 177 held-out workflows from 60 tasks, excluding
training examples and related variants from the held-out set.

\paragraph{Partner Ranking.}
We hold the formula fixed and rank procedures with identical input
and output roles. To determine whether a procedure is compatible,
we execute it with the formula and grade the result. We compare the
frozen Compatibility head used for SciBench and DS-1000 augmentation
with BGE, averaging within tasks and using 20,000 paired task
bootstrap draws.

On development tasks, the first choice is correct 63.4\% of the time
with Compatibility and 58.5\% with BGE, a difference of $+4.9$ pp
($[-12.2,22.0]$). Each held-out set includes an alternative that
runs but fails to supply the right input. Here Compatibility succeeds
on 62 sets and BGE on 79, a task-averaged difference of $-9.44$ pp
($[-18.33,-0.56]$).

\begin{figure}[!htb]
  \centering
  \includegraphics[width=\columnwidth]{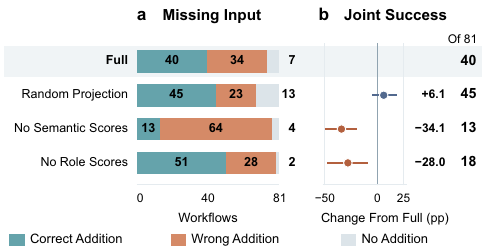}
  \caption{Across 81 workflows from 41 development tasks, we compare decisions when an input is missing (a) and joint successes across both input conditions (b). We average changes from the full model over tasks and show pointwise 95\% paired bootstrap intervals.}
  \label{fig:role-ablation}
\end{figure}

\paragraph{Representation Features.}
For each control, we refit the heads on 578 examples from 148
training tasks with identical eligibility checks. We mask Semantic
Scores, remove role signals and directional features, or replace
the encoder with a fixed random projection while retaining BGE.
Figure~\ref{fig:role-ablation} distinguishes two errors. Without Role
Scores, the agent solves 51 workflows with an input missing but adds
evidence unnecessarily on 33 of these when given the input. Without
Semantic Scores, 64 of 77 additions fail when an input is missing.

We average joint success within tasks and resample tasks 20,000 times.
The 95\% intervals for the drops without Role Scores and Semantic Scores
are $[8.5,47.6]$ and $[19.5,50.0]$ pp, respectively. With BGE fixed,
the random projection gains 6.1 pp over the pretrained encoder
(95\% interval $[-4.9,18.3]$).

\paragraph{Routing With and Without the Input.}
With all features present, the refitted heads reproduce all 162
development decisions. Bypassing Necessity leads to 19 unnecessary
additions and reduces joint successes from 40 to 27. Bypassing
Sufficiency or switching to BGE changes decisions only when the input
is missing, yielding 42 and 47 joint successes, respectively.

\begin{samepage}
We freeze the refitted heads for the paired test on held-out workflows
in Table~\ref{tab:held-input-control}. Each pair shares the raw data,
formula, and ordered list of two to seven procedures, each differing
from the formula in source, domain, and type. We grade by execution
and resample the 60 formula--procedure combinations 20,000 times to
obtain paired intervals.
\end{samepage}

\begin{table}[!htb]
  \centering
  \caption{For 177 held-out workflows, Solved counts correct answers when an input is missing and Kept counts plans retained when it is supplied. We average changes in joint success over 60 formula--procedure pairs.}
  \label{tab:held-input-control}
  \scriptsize\setlength{\tabcolsep}{0pt}\renewcommand{\arraystretch}{1.07}
  \begin{tabular*}{\columnwidth}{@{}l@{\extracolsep{\fill}}rrrrr@{}}
    \toprule
    Variant & Solved & Kept & Both & \multicolumn{2}{c}{Change (pp) [95\% CI]} \\
    \midrule
    Full & 34 & 177 & 34 & \multicolumn{2}{c}{Reference} \\
    \midrule
    $-$ Semantic Scores & 36 & 177 & 36 & $ +1.1$ & $[-8.9, 11.1]$ \\
    $-$ Role Scores & 66 & 115 & 53 & $ +11.7$ & $[1.1, 22.8]$ \\
    Random Projection & 20 & 162 & 18 & $ -9.2$ & $[-16.4, -2.8]$ \\
    \midrule
    $-$ Sufficiency & 57 & 177 & 57 & $ +13.9$ & $[6.1, 22.2]$ \\
    $-$ Necessity & 34 & 95 & 22 & $ -6.7$ & $[-12.8, -1.7]$ \\
    BGE Ordering & 54 & 177 & 54 & $ +11.1$ & $[0.0, 22.2]$ \\
    \bottomrule
  \end{tabular*}
\end{table}

When the task supplies the input, all variants solve every case,
but some still add evidence. Table~\ref{tab:held-input-control}
shows that Role Scores prevent 62 such additions while reducing
successes from 66 to 34 when the input is missing. Necessity prevents
82 unnecessary additions without changing any choice when the input
is missing.

\paragraph{Supervision for Each Head.}
We first refit the three heads for 36 epochs on 2,210 records
from 296 tasks. In the upper block of Table~\ref{tab:decision-supervision},
the One Head column shows the effect of removing supervision for
the head named in each row. The Linked Labels column removes only
labels traceable to saved solver replies (1,205 for Sufficiency
and 36 for Necessity), leaving Compatibility supervision intact.
All variants classify three of six DS-1000 cases correctly. On
SciBench, including Sufficiency labels raises the number of correct
predictions from 11/26 to 13/26. Although every variant classifies
all 24 Necessity cases correctly, omitting the Necessity labels
nearly doubles the mean squared error of the predicted probabilities.

\begingroup
\widowpenalty=10000
\paragraph{Does Supervision Change the Answer?}
To isolate the contribution of Compatibility supervision, we remove
its classification and ranking losses while holding initialization,
data, optimizer, seed, and other losses fixed. We test both the
36-epoch refit and the 60-step update on 2,417 records. Each candidate
set contains a passing and a failing choice. We bypass screening,
execute the top procedure with the formula, and grade the result.
On held-out sets, 16 choices change after 36 epochs, with five gains
offset by five losses. After 60 steps, four of twelve changed choices
affect the grade, all resulting in losses.\par
\endgroup

\begin{table}[!htb]
  \centering\footnotesize\setlength{\tabcolsep}{1pt}
  \caption{We compare development scores by head (top) and final answers with and without Compatibility supervision (bottom). The last column counts cases solved by only one variant.}
  \label{tab:decision-supervision}
  \begin{tabular*}{\columnwidth}{@{}l@{\extracolsep{\fill}}lrrr@{}}
    \toprule
    & & & \multicolumn{2}{c}{Supervision Omitted} \\
    \cmidrule(l){4-5}
    Head & Metric & Full & One Head & Linked Labels \\
    \midrule
    Sufficiency & Correct $\uparrow$ & 16/32 & 14/32 & 14/32 \\
    Necessity & Brier Score $\downarrow$ & 0.0220 & 0.0433 & 0.0281 \\
    Compatibility & Top-1 $\uparrow$ & 49/81 & 45/81 & 50/81 \\
    \midrule
    Update & Split & With & Without & \shortstack[r]{Only With /\\Only Without} \\
    \midrule
    36 Epochs & Development & 49/81 & 45/81 & 6 / 2 \\
              & Held-Out & 64/177 & 64/177 & 5 / 5 \\
    \addlinespace[2pt]
    60 Steps & Development & 51/81 & 48/81 & 3 / 0 \\
             & Held-Out & 62/177 & 66/177 & 0 / 4 \\
    \bottomrule
  \end{tabular*}
\end{table}

\section{Controlled Case Studies}
\label{app:case-studies}

\begin{figure}[!ht]
  \centering
  \includegraphics[width=\columnwidth]{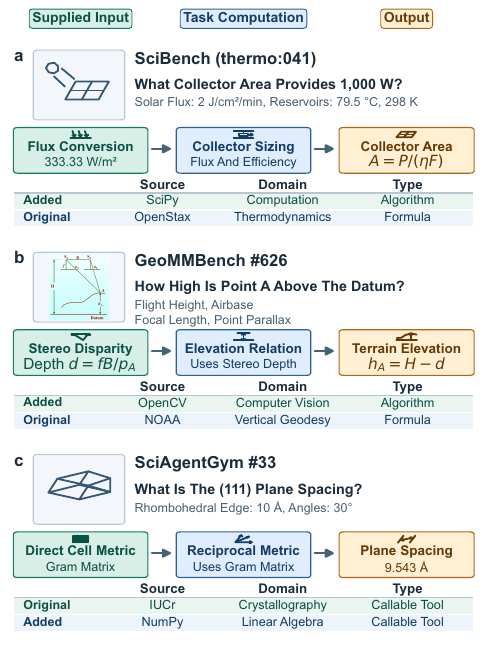}
  \caption{The arrows trace the values that connect two resources in the solar collector, stereo elevation, and crystal spacing calculations.}
  \label{fig:documented-handoffs}
\end{figure}

To identify how a second resource helps the agent, we vary one
element of the plan, its execution, or the submitted answer. Table~\ref{tab:case-handoff-controls} reports the resulting
outputs for the Qwen3.5-4B agent in the first three rows and the
Qwen3.5-9B agent in the last two. All five cases span sources and domains. SciBench, MedCalc, and
GeoMMBench also span knowledge types. Figure~\ref{fig:documented-handoffs}
traces three of the calculations.

\begin{table}[!ht]
  \centering
  \footnotesize
  \setlength{\tabcolsep}{1pt}\renewcommand{\arraystretch}{1.12}
  \caption{We compare each agent's output under the full plan with its output after the indicated intervention. For MedCalc, we count correct answers across 11 development cases.}
  \label{tab:case-handoff-controls}
  \label{tab:heterogeneity-attribution}
  \begin{tabular*}{\columnwidth}{@{}l@{\extracolsep{\fill}}lrr@{}}
    \toprule
    Benchmark & Intervention & Full & Control \\
    \midrule
    \shortstack[l]{SciBench\\\scriptsize Solar Flux}
      & Skip Run Plan & $19.68\,\mathrm{m}^2$ & $3{,}300.3\,\mathrm{m}^2$ \\[2pt]
    \shortstack[l]{DS-1000\\\scriptsize Row-Aligned Values}
      & Use Extract & Pass & Assertion Error \\[2pt]
    \shortstack[l]{MedCalc\\\scriptsize Height In Inches}
      & Model Reply & 10/11 & 3/11 \\[2pt]
    \shortstack[l]{GeoMMBench\\\scriptsize Stereo Depth}
      & Drop Resource & Choice C & Choice A \\[2pt]
    \shortstack[l]{SciAgentGym\\\scriptsize Gram Matrix}
      & Replace Tool & $9.543\,\text{\AA}$ & $5.774\,\text{\AA}$ \\
    \bottomrule
  \end{tabular*}
\end{table}

\paragraph{DS-1000.}
Task 506 asks the agent to filter values while returning one output
per row. The pandas reference explains how to filter, but the
result must still align with the original rows. NumPy's
\texttt{where} preserves that alignment by inserting missing values
where the condition fails. Replacing it with \texttt{extract} keeps
the matching values but drops unmatched rows. The program therefore
fails the tests even though it applies the intended filter.

\paragraph{MedCalc.}
A unit reference supplies height in inches to an ideal body weight
calculator. To distinguish the effect of computing the value from
that of submitting it, we hold the calculation fixed across 11
development runs and compare the checked value with the model reply.
The model reply passes in three cases. Submit Result preserves all
three successes and yields seven more correct answers.

\paragraph{SciBench.}
In Figure~\ref{fig:documented-handoffs}(a), Run Plan converts solar
flux to $333.33\,\mathrm{W/m^2}$. The reservoir temperatures imply
a Carnot efficiency of $1-298/352.65$, giving a collector area of
$19.36\,\mathrm{m}^2$. The agent submits $19.68\,\mathrm{m}^2$,
which passes the benchmark grader. Without Run Plan, the agent
sees the same reference but skips the conversion and submits an
incorrect estimate of $3{,}300.3\,\mathrm{m}^2$.

\paragraph{GeoMMBench.}
The stereo task in Figure~\ref{fig:documented-handoffs}(b) complements
the radar example in Figure~\ref{fig:repair-evidence}(b). The vision
algorithm estimates depth from a stereo pair, and a geodetic formula
relates that depth to elevation. Removing either resource leads to
an incorrect answer. However, the stereo method alone succeeds if
we give the agent the relation to the reference datum. With the
answer format fixed, the pair also succeeds without a separate tool
result. The formula therefore contributes the relation between
stereo depth and elevation, which the vision algorithm alone
cannot establish.

\paragraph{SciAgentGym.}
In Figure~\ref{fig:documented-handoffs}(c), a crystallography tool
produces the Gram matrix of a rhombohedral cell. The agent uses
NumPy to invert this matrix and compute the spacing between $(111)$
planes. Assuming orthogonal axes underestimates the spacing because
it ignores the angles between the axes. Neither retrying the original
plan nor removing the tool yields the correct answer. As Table~\ref{tab:case-handoff-controls} shows, replacing the
tool changes the estimated spacing from $9.543\,\text{\AA}$ to
$5.774\,\text{\AA}$. The matrix carries the cell geometry into the calculation.

\end{document}